\documentclass[11pt, a4paper, logo, copyright]{eai}
\usepackage{shlab}

\usepackage[authoryear, sort&compress, round]{natbib}
\usepackage[]{mdframed}

\usepackage{dblfloatfix}

\usepackage{amsmath,amsfonts,bm}
\usepackage{multirow}
\usepackage{subcaption}
\usepackage{wrapfig}

\def\eqref#1{equation~\ref{#1}}

\def\1{\bm{1}}

\DeclareMathAlphabet{\mathsfit}{\encodingdefault}{\sfdefault}{m}{sl}
\SetMathAlphabet{\mathsfit}{bold}{\encodingdefault}{\sfdefault}{bx}{n}

\usepackage{listings}
\usepackage{hyperref}
\usepackage{url}
\usepackage{graphicx}
\usepackage{amsmath} %
\usepackage{mathrsfs} %
\usepackage{etoolbox}
\usepackage{cleveref}
\usepackage{tcolorbox}
\usepackage{colortbl}
\usepackage{booktabs}       %
\usepackage{amsfonts}       %
\usepackage{nicefrac}       %
\usepackage{microtype}      %
\usepackage{caption}
\usepackage{xspace} %
\usepackage{subcaption}
\usepackage{algorithm}
\usepackage{algorithmic}
\usepackage{multirow}
\usepackage{lipsum}

\usepackage{adjustbox}

\usepackage{booktabs} %
\usepackage{enumitem}%
\setlist[itemize]{noitemsep, topsep=0pt}
\usepackage{enumitem,kantlipsum}

\usepackage{multicol,multirow} 
\usepackage{graphicx}    
\usepackage{pifont}
\usepackage{minted}
\usepackage{ulem}
\usepackage{xcolor}
\usepackage{longtable}
\usepackage{makecell} 
\usepackage{listings}
\usepackage{xcolor}
\usepackage[T1]{fontenc}
\usepackage{placeins}
\usepackage{float}
\usepackage{wrapfig}

\makeatletter
\newenvironment{bodylayout}{%
  \c@topnumber=1\relax
  \c@bottomnumber=0\relax
  \c@totalnumber=1\relax
  \setlength{\@fptop}{0pt}%
  \setlength{\@fpsep}{\textheight}
}{\clearpage}
\makeatother

\lstdefinestyle{yamlstyle}{
    basicstyle=\ttfamily\footnotesize,
    numbers=left,
    numberstyle=\tiny,
    stepnumber=1,
    numbersep=6pt,
    frame=single,
    framerule=0.5pt,
    breaklines=true,
    breakatwhitespace=true,
    tabsize=2,
    captionpos=b,
    keywordstyle=\color{blue},
    commentstyle=\color{gray},
    stringstyle=\color{teal},
}

\newlength\savewidth

\definecolor{baselinecolor}{HTML}{d6eaf8}

\definecolor{mygray}{gray}{0.4}

\AtBeginEnvironment{tcolorbox}{\tiny}

\newcount\Comments  %
\usepackage{color}
\definecolor{darkred}{rgb}{0.9,0,0}
\definecolor{darkgreen}{rgb}{0,0.5,0}
\definecolor{darkblue}{rgb}{0,0,0.7}
\definecolor{purple}{rgb}{.6, 0,.6}
\definecolor{orange}{rgb}{1.0,0.64,0}

\definecolor{deemph}{gray}{0.6}

\definecolor{baselinecolor}{gray}{.9}
\definecolor{yellow}{RGB}{218,165,32}
\definecolor{lightcyan}{rgb}{0.88, 1.0, 1.0}
\definecolor{lightskyblue}{rgb}{0.53, 0.81, 0.98}
\definecolor{aliceblue}{rgb}{0.94, 0.97, 1.0}
\definecolor{LightSlateBlue}{RGB}{70,130,180}
\definecolor{DeepBlue}{RGB}{65,100,170}
\definecolor{DeepPurple}{RGB}{136,105,160}
\definecolor{LightGreen}{RGB}{59,125,35}
\definecolor{LightRed}{RGB}{234,66,53}
\definecolor{cvprblue}{rgb}{0.21,0.49,0.74}

\definecolor{mypink}{RGB}{254,102,140}
\definecolor{myclay}{RGB}{59,182,176}

\newcommand{\kibitz}[2]{\ifnum\Comments=1\textcolor{#1}{#2}\fi}

\title{SAGE-LabBench: A Hierarchical Benchmark for Bimanual Manipulation in Scientific Laboratory Workflows}

\renewcommand{\today}{}

\author[]{Shanghai AI Laboratory \\ {Full author list in \hyperref[sec:contributors]{Contributors} section}}

\renewcommand{\footnoterule}{%
  \kern -3pt
  \hrule width 1.0\columnwidth height 0.5pt
  \kern 2.6pt
}

\begin{document}

\begin{abstract}
Reliable laboratory automation requires robot policies to coordinate material handling, apparatus manipulation, and dependent operations, yet their performance on extended physical workflows remains insufficiently characterized.
We introduce SAGE-LabBench, a real-robot wet-lab benchmark comprising ten tasks across two embodiments, Flexiv Rizon~4 and Franka Research~3.
The tasks span basic single-arm manipulation, precise bimanual operations, and long-horizon bimanual workflows, supported by 2,000 demonstrations totaling 53.67~h.
To connect this benchmark with generalist policies, we develop RoboBridge, a unified infrastructure supporting vision-language-action (VLA) models and world action models (WAMs).
RoboBridge provides shared data converters, training templates, deployment routines, and standardized observation-action interfaces, so that heterogeneous policy implementations can be trained and evaluated within a common workflow. 
We further establish a laboratory evaluation protocol that combines success rate (SR), which measures complete task execution, with compliance rate (CR), which measures the fraction of prescribed steps completed.
Task-specific criteria assess object placement, and equipment states under varied initial object positions and explicit time limits.
The two strongest policies, InternVLA-A1.5 and $\pi_{0.5}$, reach comparable overall success rates of 67.8\% and 67.5\%, yet the best average success on long-horizon tasks is only 56.3\%, and the evaluated WAM falls to 18.1\%.
Together, SAGE-LabBench provide a common foundation for developing and assessing generalist policies for physical laboratory automation.

\end{abstract}

\maketitle
\enlargethispage{3\baselineskip}
\vspace{-10pt}
\begin{figure}[h]
    \centering
    \includegraphics[width=\textwidth]{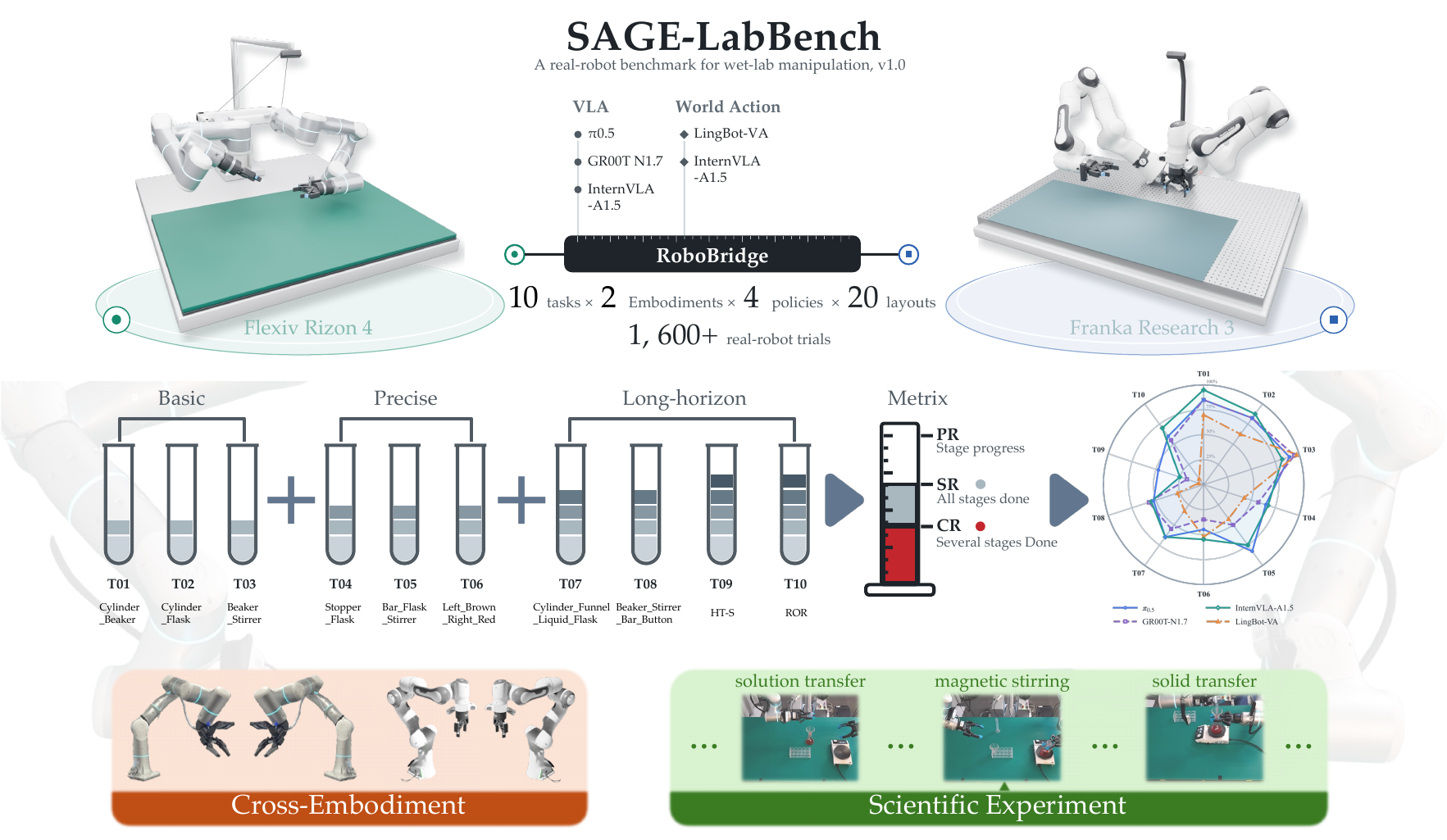} 
    \caption{
\textbf{Overview of SAGE-LabBench.} 
The benchmark comprises ten real-robot wet-lab tasks on Flexiv Rizon~4 and Franka Research~3, organized into basic single-arm manipulation, precise bimanual manipulation, and long-horizon bimanual workflows.
RoboBridge connects both embodiments with vision-language-action models, world action models through a shared deployment and evaluation infrastructure.
    }
\label{fig:teaser}
\end{figure}

\begin{bodylayout}

\section{Introduction}
\label{sec:introduction}

Vision-language-action (VLA) models have substantially advanced household manipulation by combining visual perception, language understanding, and motor control~\citep{rt2_2023,openvla_2025,pi0_2025}, with recent systems generalizing across unfamiliar homes and performing activities such as clearing dishes and organizing household objects~\citep{pi05_2025}.
World action model (WAM) further integrate predictions of visual dynamics with action generation, demonstrating promising performance on extended household routines such as breakfast preparation and motivating their application to tasks requiring sustained interaction with changing environments~\citep{lingbotva_2026}.
Nevertheless, extending these capabilities to autonomous scientiﬁc laboratories remains challenging because experimental procedures impose tightly coupled requirements on material handling, apparatus configuration, and the order of operations. 
Representative laboratory benchmarks and learning pipelines still derive much of their evidence from simulation, which provides scalable supervision but leaves important questions about reliable physical execution unresolved~\citep{lan2025autobio,li2025labutopia,ren2026labvla}.

Existing laboratory benchmarks have demonstrated selected skills~\citep{burger2020roboticchemist}, but their evaluations are largely confined to simulation~\citep{wang2026liquidlab}, 
single-arm platforms~\citep{ren2026labvla}, or short sequences, 
and therefore provide limited evidence of competence in extended bimanual procedures.
AutoBio~\citep{lan2025autobio} evaluates laboratory manipulation in simulation, including a trajectory-concatenation experiment that joins opening and closing a thermal-cycler lid. 
LabVLA supplements simulated training and evaluation with four tasks on a single Franka arm~\citep{ren2026labvla}, each comprising two to four primitives for shaking, pouring, magnetic-stirrer operation, or stopper handling.
To investigate the physical execution capabilities needed for closed-loop scientific experimentation, we introduce SAGE-LabBench, a real-robot wet-lab benchmark comprising ten tasks across two embodiments and three levels of manipulation complexity. 


Automated laboratory workflows can still depend on human preparation even when their central liquid-handling steps are executed programmatically~\citep{tom2024selfdriving}. 
Standalone Opentrons and Hamilton configurations can require operators to arrange labware, supply reagents, or load carriers before execution, with the degree of manual intervention depending on the available grippers, loading mechanisms, and peripheral integration~\citep{wang2026liquidlab}.
Scientific protocols additionally impose explicit requirements on transfer accuracy, containment, and instrument state, making successful motion execution only one component of experimental correctness~\citep{darvish2025organa}. 
A procedure may require delivering a specified liquid volume while avoiding spillage, or confirming that a stirrer has reached the required operating state before the next manipulation begins. 
The dependence on physical preparation and verification therefore remains a substantial bottleneck for end-to-end laboratory automation~\citep{tom2024selfdriving,darvish2025organa}. 
Addressing this gap requires representative real-robot demonstrations and policies that connect written instructions with visual feedback and continuous control, making VLAs a suitable framework for learning reusable laboratory skills~\citep{openvla_2025,pi0_2025}. 
Accordingly, SAGE-LabBench focuses on wet-lab manipulation to provide a common basis for learning and evaluating these physical capabilities, supporting the development of laboratory agents that execute multistep procedures with consistent coordination and observable task completion.

\begin{table*}[!t]
\centering
\caption{Comparison of laboratory robotics benchmarks and learning
frameworks. Embodiment support does not imply demonstrated
cross-embodiment transfer.}
\label{tab:lab_benchmark_comparison}
\small
\setlength{\tabcolsep}{3pt}
\renewcommand{\arraystretch}{1.15}

\begin{tabularx}{\textwidth}{
    @{}>{\raggedright\arraybackslash}p{0.13\textwidth}
    *{4}{>{\raggedright\arraybackslash}X}@{}
}
\toprule
\textbf{Work} &
\textbf{Real-robot closed loop} &
\textbf{Bimanual dependence} &
\textbf{Multiple embodiments} &
\textbf{Process metrics} \\
\midrule

LiquidLab \newline
\citep{wang2026liquidlab} &
No; simulation only &
Coordinated pipette holding and actuation (sim.) &
Single-/dual-arm Panda configurations (sim.) &
Cumulative sub-goal SR $S_k$ ($\pi_0$) \\

\addlinespace[2pt]
SafeLab \newline
\citep{bai2026safelab} &
No; open-loop replay only &
Lifting and handovers (sim.) &
4 supported; 1 evaluated &
Trajectory-wide SSR \\

\addlinespace[2pt]
AutoBio \newline
\citep{lan2025autobio} &
No; simulation only &
Cap handling and pipetting (sim.) &
3 robot--gripper configurations (sim.) &
Panel progress; otherwise SR \\

\addlinespace[2pt]
LabUtopia \newline
\citep{li2025labutopia} &
No; simulation only &
Not evaluated &
Panda and Fetch (sim.) &
Sub-step SR \\

\addlinespace[2pt]
LabVLA \newline
\citep{ren2026labvla} &
Yes; 4 tasks &
Data support; evaluation NR &
16 sim. profiles; 1 real platform &
No process score reported \\

\midrule
\textbf{SAGE-LabBench (Ours)} &
Yes; 10 tasks &
Dependent, long-horizon workflows &
Rizon 4 and FR3 (real) &
SR and step-completion CR \\

\bottomrule
\end{tabularx}

\smallskip
\parbox{\textwidth}{\footnotesize
\textit{Notes.}
Sim.: simulation; NR: not reported.
SR: success rate; SSR: safe success rate;
CR: procedural compliance rate, measured as the fraction of
prescribed steps completed in SAGE-LabBench.
LiquidLab uses single- and dual-arm configurations of the same
Panda arm family. Its $S_k$ measures the fraction of rollouts
achieving all of the first $k$ annotated sub-goals,
with results reported for $\pi_0$.
}
\end{table*}

This work advances the systematic evaluation of generalist robot policies in scientific laboratories through three complementary contributions in benchmark design, model integration, and performance assessment, summarized below.
SAGE-LabBench provides ten real-robot wet-lab tasks with 2,000 synchronized demonstrations across two robotic embodiments; 
RoboBridge lets heterogeneous VLA and WAM implementations share data conversion, training, deployment, and real-robot evaluation; 
and the evaluation protocol pairs task success rate (SR) with procedural compliance rate (CR) under task-specific criteria, randomized initial configurations, and prescribed time limits, distinguishing partial procedural progress from complete execution.
Evaluating three VLAs and one WAM, we find that competence on short-horizon liquid handling does not carry over to extended bimanual workflows: 
the best average success rate drops from {88.3\%} on basic tasks to {56.3\%} on long-horizon tasks.

The main contributions are summarized as follows:
\begin{itemize}
    \item We introduce SAGE-LabBench, a real-robot wet-lab benchmark comprising ten tasks and 2,000 demonstrations across two embodiments, spanning basic single-arm, precise bimanual, and long-horizon bimanual manipulation.

    \item We develop RoboBridge, a unified infrastructure connecting SAGE-LabBench with VLA and WAM policies through shared data conversion, training, deployment, and standardized observation-action interfaces.

    \item We establish a laboratory evaluation framework combining task success and procedural compliance with task-specific criteria to assess procedural progress and complete execution across manipulation tasks.
\end{itemize}

\begin{figure*}[!t]
    \centering\includegraphics[width=\linewidth]{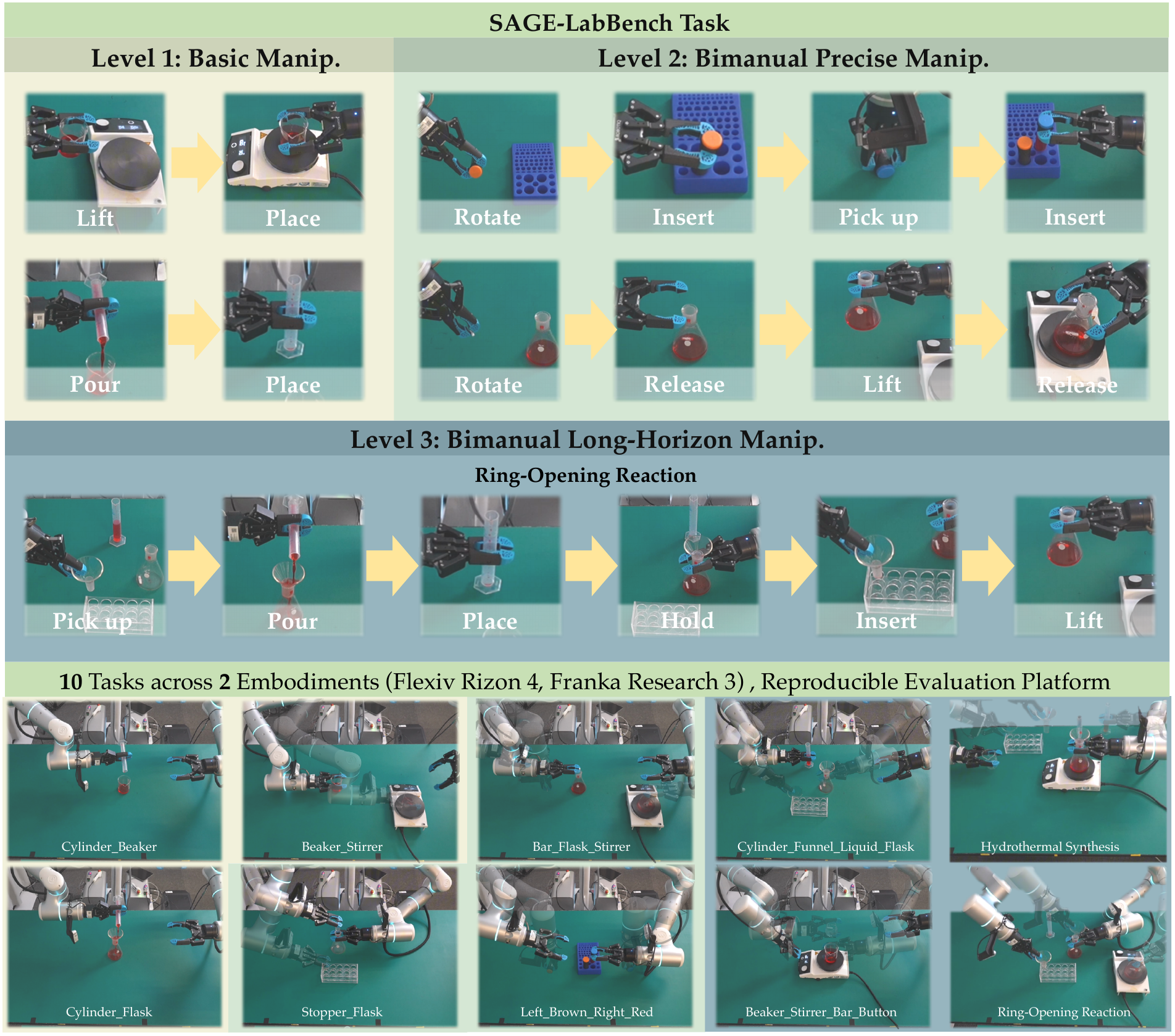}
    \caption{\textbf{An overview of our hierarchical wet-lab benchmark. } 
    LabBench structures scientific tasks across three levels, from basic single-arm manipulations to bimanual long-horizon experiments, enabling rigorous evaluation of embodied models in realistic laboratory.}
    \label{fig:task_teaser}
\end{figure*}

\section{Related Work}
\label{sec:related_work}

\subsection{Laboratory Manipulation Benchmarks.}
Existing robot manipulation datasets have expanded coverage of household and tabletop skills~\citep{zhao2023aloha,fu2025mobilealoha}, but success on short-horizon tasks, such as isolated grasping and placement, provides limited evidence of competence in complete laboratory procedures~\cite{darvish2026matterix}.
Such evaluations underrepresent the dependencies and hierarchical organization of extended manipulation, where both arms must coordinate across successive subgoals, evolving object states, and changes in contact and support. 
Dedicated real-robot resources for wet-lab manipulation are still emerging, including datasets of scientiﬁc skills and multistep experiments, leaving systematic comparison of generalist policies across embodiments and task hierarchies an important evaluation problem~\cite{bai2026safelab}. 
BEHAVIOR-1K~\citep{li2023behavior1k} and FluidLab~\citep{xian2023fluidlab} support liquid interactions in everyday activities and general fluid-manipulation scenarios, respectively, providing useful physical diversity while addressing task distributions distinct from laboratory-specific apparatus and protocols. 
AutoBio~\citep{lan2025autobio} models laboratory instruments and pipetting with volume-conserving, quasi-static liquid surfaces, and its reported evaluation primarily uses pose and contact checkpoints to assess task completion. 
LabUtopia incorporates a position-based dynamics fluid model and laboratory pouring and stirring tasks, while its published primitive-level criteria emphasize container orientation, tool geometry, prescribed motion, and a single metric without evaluating stage-wise success~\citep{li2025labutopia}.

These gaps motivate evaluating VLA policies through real liquid and solid transfer, coordinated apparatus preparation, and verified equipment states within a reproducible benchmark that quantifies both task completion and progress through longer experimental workflows.

\subsection{Bimanual Manipulation for Laboratory Automation.}
Bimanual manipulation requires two robotic arms to coordinate their interactions with the environment toward a shared task objective and represents an essential yet demanding robotic capability~\citep{grotz2024peract2}. 
RoboTwin 2.0~\citep{chen2026robotwin2} and RLBench2~\citep{grotz2024peract2} facilitate data-driven policy learning by providing bimanual task suites accompanied by expert demonstrations. 
Nevertheless, short task horizons and weak coupling between the arms limit how well existing benchmarks capture the complexity of cooperative manipulation in real environments. 
Specifically, these benchmarks~\citep{openx_2024,khazatsky2024droid,liu2023libero} tend to emphasize brief sequences of manipulation primitives, such as grasping and placement, offering limited coverage of the temporal dependencies and hierarchical organization inherent in extended physical tasks. 
Furthermore, many tasks require little interarm coordination, as the manipulators operate independently or perform their assigned actions during nonoverlapping intervals. 

Accordingly, we introduce SAGE-LabBench, a real-robot dataset emphasizing long-horizon bimanual manipulation for scientific laboratory automation. 
Through demonstrations across two embodiments and hierarchically organized tasks, it supports learning and evaluating policies for coordinated material handling, sustained interarm cooperation, and reliable execution of multistep experimental procedures with reduced reliance on human intervention.

\section{SAGE-LabBench}
\label{sec:SAGE-LabBench}

\begin{figure*}[htbp]
    \centering\includegraphics[width=\linewidth]{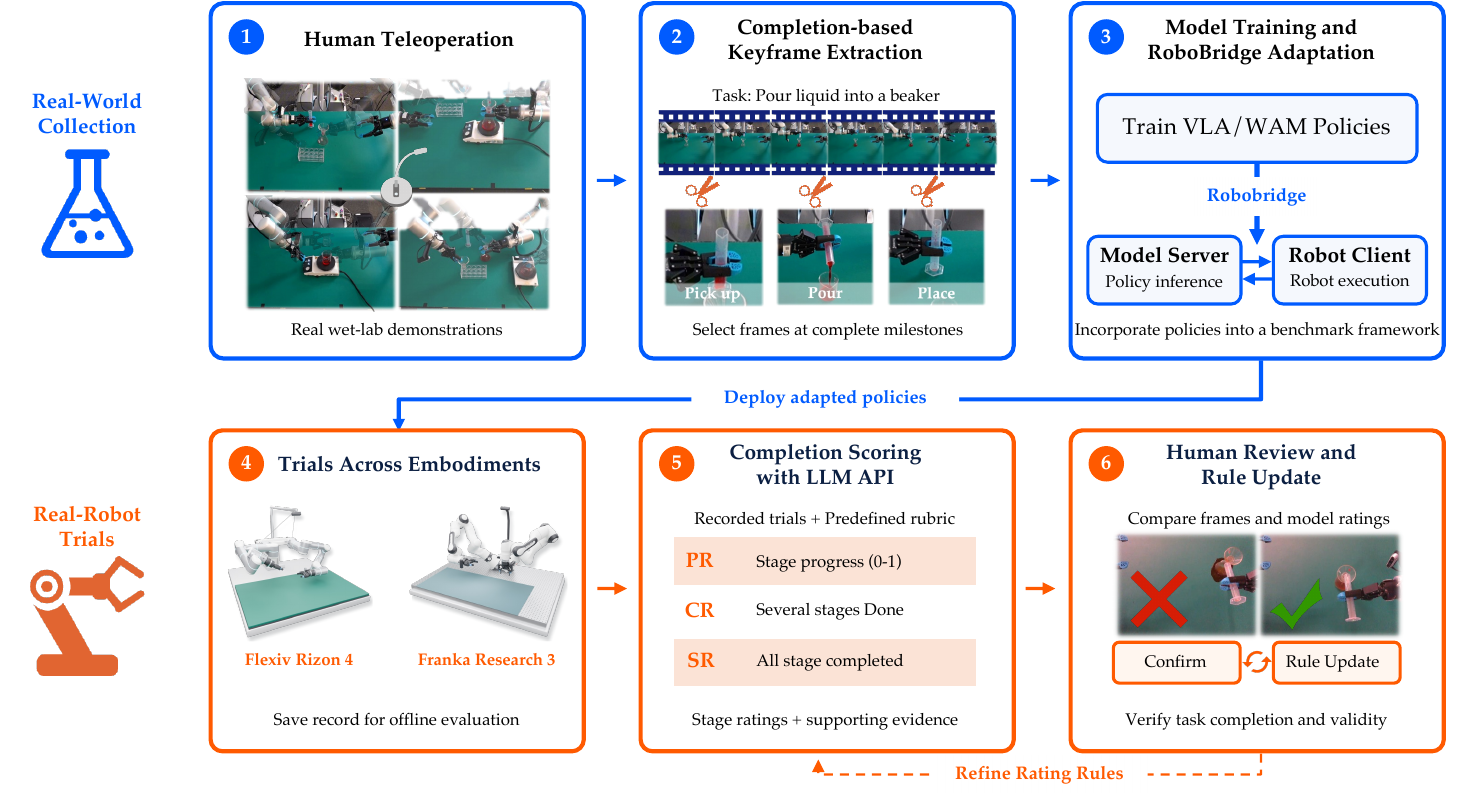}
    \caption{
\textbf{Overview of the SAGE-LabBench workflow.}
The pipeline connects teleoperated demonstrations and milestone keyframe extraction with policy training and deployment through RoboBridge.
Trials on Flexiv Rizon~4 and Franka Research~3 undergo LLM-assisted scoring and human review to assess procedural completion and refine task-specific evaluation rules.
    }
    \label{fig:robobridge}
\end{figure*}

SAGE-LabBench provides a real-robot platform for evaluating laboratory manipulation across ten tasks and two robotic embodiments.
Hierarchically organized tasks progress from basic single-arm operations to precise bimanual manipulation and long-horizon bimanual workflows involving material transfer and apparatus interaction.
The benchmark combines synchronized multimodal demonstrations with RoboBridge, a unified infrastructure connecting vision-language-action and world action models.
This section presents the task hierarchy, dataset, and infrastructure supporting policy training, deployment, and evaluation.

\subsection{Hierarchical Task Design}

Scientific laboratory procedures are inherently organized into distinct operational levels. 
A complete protocol can be decomposed into reusable action primitives, each pursuing a relatively independent objective across different experimental settings. 
Laboratory automation therefore requires reliable execution of individual primitives and their coordinated composition into complete experimental workflows. 
Evaluation based solely on the terminal outcome obscures performance differences between elementary skills and their sequential coordination. 
A hierarchical formulation consequently enables more detailed assessment of manipulation capabilities across increasing levels of task complexity.

\paragraph{Basic wet-lab manipulation} comprises three single-arm tasks that assess free-surface liquid handling through controlled pouring and stable container placement.
These tasks include \texttt{Cylinder\_Beaker}, \texttt{Cylinder\_Flask}, and \texttt{Beaker\_Stirrer}. 
The first two require transferring liquid from a graduated cylinder into a beaker or a flask through a prepositioned funnel, followed by restoring the cylinder upright. 
The third requires transporting a partially filled beaker upright and placing it stably on a magnetic stirrer.
Pouring tasks additionally require liquid delivery to the designated receiver, an upright final cylinder pose, and no visible spills on the work surface.
\texttt{Beaker\_Stirrer} requires stable placement on the stirrer plate. 


\begin{figure}[htbp]
    \centering\includegraphics[width=\linewidth]{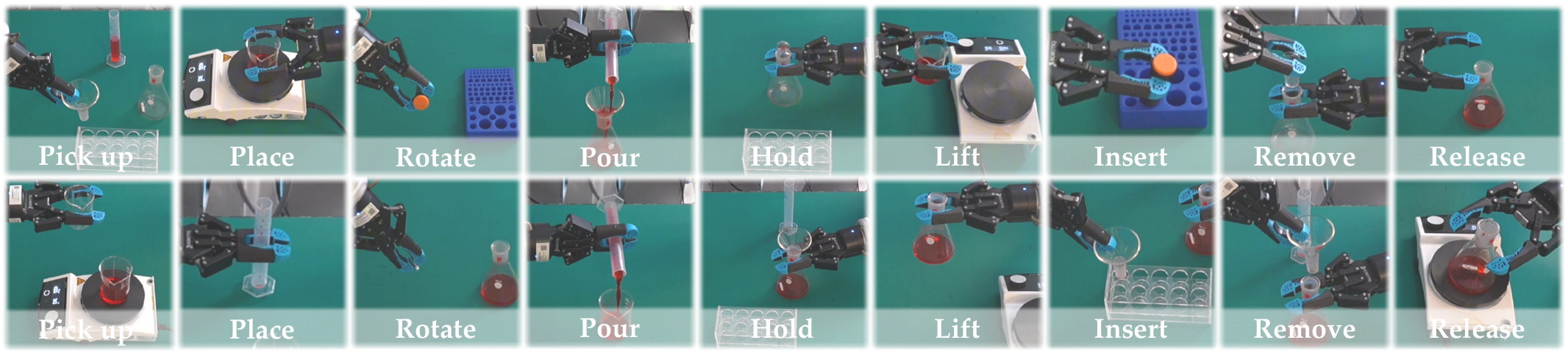}
    \caption{
\textbf{Skill Diversity in LabBench.}
Representative physical demonstrations illustrate nine manipulation primitives: picking up, placing, rotating, pouring, holding, lifting, inserting, removing, and releasing.
The two rows provide examples involving laboratory vessels, funnels, and centrifuge tubes, highlighting object reorientation, constrained insertion, and coordinated stabilization.
    }
    \label{fig:atomic_action}
    \vspace{-10pt}
\end{figure}

\paragraph{Bimanual precise wet-lab manipulation} comprises three tasks emphasizing coordinated stabilization, constrained insertion, and controlled extraction. 
These tasks require accurate alignment during object placement and insertion, together with stable handling of laboratory vessels.
The tasks include \texttt{Stopper\_Flask}, \texttt{Bar\_Flask\_Stirrer}, and \texttt{Left\_Brown\_Right\_Red}. 
They respectively require stabilizing a flask while extracting and storing its stopper, inserting a magnetic stir bar into a flask before positioning the flask on a stirrer, and inserting both centrifuge tubes into the blue box.
The main challenge lies in preserving alignment and object stability throughout successive contacts. 
Stopper extraction requires coordinated support to prevent flask displacement, while subsequent placement requires alignment with a rack opening. 
Stir bar insertion combines manipulation of a small component with transport of a filled vessel. 
For the tube-insertion task, success requires only that both tubes are inserted into the blue box.

\paragraph{Bimanual long-horizon wet-lab manipulation} comprises four tasks that combine material transfer, vessel handling, and instrument operation into continuous scientific wet-lab workflows. 
Whereas AutoBio evaluates trajectory concatenation through thermal-cycler lid opening and closing and LabUtopia includes a beaker-cleaning sequence, SAGE-LabBench evaluates integrated bimanual workflows involving liquid and solid transfer on physical robots. 
The four tasks are \texttt{Cylinder\_Funnel\_Liquid\_Flask}, \texttt{Beaker\_Stirrer\_Bar\_Button}, Hydrothermal Synthesis (HT-S), and Ring-Opening Reaction (ROR). 
\texttt{Cylinder\_Funnel\_Liquid\_Flask} combines funnel insertion, liquid transfer, restoration of the cylinder to an upright pose, and funnel retrieval. 
\texttt{Beaker\_Stirrer\_Bar\_Button} requires placing a filled beaker on the stirrer, transferring a stir bar from another beaker, and pressing the stop button. 
\texttt{HT-S} involves sequential liquid and solid transfer through a funnel into a flask on the stirrer, followed by funnel removal and storage. 
\texttt{ROR} combines funnel placement, liquid transfer, funnel retrieval, and stable positioning of the flask on the stirrer. 
These tasks assess sustained coordination across dependent operations. 
Policies must maintain vessel stability, control material transfer, track intermediate object states, and transition between arm roles and equipment interactions. 

\subsection{Dataset Statistics and Infrastructure}

\paragraph{Dataset Tasks and Statistics.}
Using the parallel collection pipeline described above, we construct the SAGE-LabBench dataset covering all $10$ tasks across $2$ embodiments, i.e., Flexiv Rizon 4 and Franka Research 3. 
Each episode records synchronized RGB streams from the agent-view and wrist cameras, together with robot joint and end-effector states. 
The dataset comprises $2,000$ demonstration episodes totaling $53.67$ h, all of which are used for policy training.
Table~\ref{tab:dataset-main} summarizes the demonstration statistics by task and embodiment.

\begin{table}[t]
    \centering
    \caption{Demonstration statistics by task and embodiment.
    Each task has 100 episodes per embodiment (1,000 per embodiment;
    2,000 total). Total duration pools both embodiments. Durations are
    computed from unrounded frame counts at 30\,fps and rounded to two decimals.}
    \label{tab:dataset-main}
    \small
    \definecolor{datasetMainGroup}{HTML}{EDEDED}
    \setlength{\tabcolsep}{3pt}
    \renewcommand{\arraystretch}{1.08}
    \begin{tabularx}{\linewidth}{@{}l>{\raggedright\arraybackslash\ttfamily\footnotesize}Xrrr@{}}
        \toprule
        \multirow{2}{*}[-0.5ex]{\textbf{Task ID}} & \normalfont\small\multirow{2}{*}[-0.5ex]{\textbf{Task name}} & \multicolumn{2}{c}{Mean duration (s)} & Total \\
        \cmidrule(lr){3-4}
        & & Flexiv & Franka & duration (h) \\
        \midrule
        \rowcolor{datasetMainGroup}
        \multicolumn{5}{@{}l}{\textit{Basic wet-lab manipulation}} \\
        T01 & Cylinder\_\allowbreak Beaker & 48.52 & 68.86 & 3.26 \\
        T02 & Cylinder\_\allowbreak Flask & 52.83 & 71.83 & 3.46 \\
        T03 & Beaker\_\allowbreak Stirrer & 46.28 & 45.78 & 2.56 \\
        \addlinespace[3pt]
        \rowcolor{datasetMainGroup}
        \multicolumn{5}{@{}l}{\textit{Bimanual precise wet-lab manipulation}} \\
        T04 & Stopper\_\allowbreak Flask & 55.65 & 72.29 & 3.55 \\
        T05 & Bar\_\allowbreak Flask\_\allowbreak Stirrer & 72.16 & 84.03 & 4.34 \\
        T06 & Left\_\allowbreak Brown\_\allowbreak Right\_\allowbreak Red & 63.63 & 90.53 & 4.28 \\
        \addlinespace[3pt]
        \rowcolor{datasetMainGroup}
        \multicolumn{5}{@{}l}{\textit{Bimanual long-horizon wet-lab manipulation}} \\
        T07 & Cylinder\_\allowbreak Funnel\_\allowbreak Liquid\_\allowbreak Flask & 130.41 & 176.47 & 8.52 \\
        T08 & Beaker\_\allowbreak Stirrer\_\allowbreak Bar\_\allowbreak Button & 82.66 & 110.81 & 5.37 \\
        T09 & HT-S & 137.92 & 190.40 & 9.12 \\
        T10 & ROR & 150.56 & 180.65 & 9.20 \\
        \midrule
        \multicolumn{2}{@{}l}{\textbf{All tasks}} & \textbf{84.06} & \textbf{109.17} & \textbf{53.67} \\
        \bottomrule
    \end{tabularx}
\end{table}

\paragraph{RoboBridge} 
Figure~\ref{fig:robobridge} summarizes the workflow from demonstration collection to real-robot evaluation.
A large language model (LLM) uses a predefined rubric to produce stage-level ratings with supporting visual evidence.
Human reviewers compare these ratings with the recordings, verify criterion satisfaction, and refine the scoring rules.
This workflow links observable execution outcomes to procedural compliance and task success.
RoboBridge provides a unified software infrastructure for integrating heterogeneous policies into SAGE-LabBench.
Shared data converters, training templates, and deployment routines accommodate differences in data formats, preprocessing, action representations, and runtime environments.
A standardized observation-action interface connects model servers with robot clients, i.e., the server processes observations and predicts actions, while the client executes the actions and returns updated observations.
This architecture supports VLA models, WAMs, and zero-shot policies, with training applied where appropriate, and enables deployment and evaluation on Flexiv Rizon~4 and Franka Research~3.
Recorded trials support subsequent assessment of procedural compliance and task success under the benchmark's task-specific criteria.

\section{Experiments}
\label{sec:experiments}




\begin{table*}[t]
    \centering
    \small
    \definecolor{taskBenchmarkBest}{HTML}{A8D18D}
    \definecolor{taskBenchmarkSecond}{HTML}{E2EFDA}
    \definecolor{taskBenchmarkGroup}{HTML}{EDEDED}
    \setlength{\tabcolsep}{1.5pt}
    \setlength{\fboxsep}{0.8pt}
    \renewcommand{\arraystretch}{1.03}
    \caption[Closed-loop success rates (0--1) on LabBench.]{Closed-loop success rates (0--1) on LabBench. 
    All VLAs are trained jointly across tasks. 
    Tasks are grouped by manipulation category. 
    The \protect\colorbox{taskBenchmarkBest}{\textbf{best}} and \protect\colorbox{taskBenchmarkSecond}{second-best} nonzero rates per row are highlighted.}
    \label{tab:task_benchmark_SR}
    \begin{tabularx}{\linewidth}{>{\raggedright\arraybackslash}p{0.07\linewidth}>{\raggedright\arraybackslash}p{0.36\linewidth}*{4}{>{\centering\arraybackslash}X}}
        \toprule
        \textbf{Task ID} & \textbf{Task name} & $\boldsymbol{\pi}_{0.5}$ & \textbf{GR00T-N1.7} & \textbf{InternVLA-A1.5} & \textbf{LingBot-VA} \\
        \midrule
        \rowcolor{taskBenchmarkGroup}
        \multicolumn{6}{l}{\textit{Basic wet-lab manipulation}} \\
        T01 & Cylinder\_Beaker
            & \cellcolor{taskBenchmarkSecond}0.850 & \cellcolor{taskBenchmarkSecond}0.850 & \cellcolor{taskBenchmarkBest}\textbf{0.950} & 0.700 \\
        T02 & Cylinder\_Flask
            & \cellcolor{taskBenchmarkSecond}0.825 & \cellcolor{taskBenchmarkSecond}0.825 & \cellcolor{taskBenchmarkBest}\textbf{0.875} & 0.625 \\
        T03 & Beaker\_Stirrer
            & 0.900 & \cellcolor{taskBenchmarkSecond}0.950 & 0.825 & \cellcolor{taskBenchmarkBest}\textbf{0.975} \\
        \rowcolor{taskBenchmarkGroup}
        \multicolumn{6}{l}{\textit{Bimanual precise wet-lab manipulation}} \\
        T04 & Stopper\_Flask
            & \cellcolor{taskBenchmarkSecond}0.650 & 0.575 & \cellcolor{taskBenchmarkBest}\textbf{0.675} & 0.425 \\
        T05 & Bar\_Flask\_Stirrer
            & \cellcolor{taskBenchmarkBest}\textbf{0.825} & 0.500 & \cellcolor{taskBenchmarkSecond}0.750 & 0.425 \\
        T06 & Left\_Brown\_Right\_Red
            & 0.450 & 0.350 & \cellcolor{taskBenchmarkBest}\textbf{0.550} & \cellcolor{taskBenchmarkSecond}0.525 \\
        \rowcolor{taskBenchmarkGroup}
        \multicolumn{6}{l}{\textit{Bimanual long-horizon wet-lab manipulation}} \\
        T07 & Cylinder\_Funnel\_Liquid\_Flask
            & \cellcolor{taskBenchmarkBest}\textbf{0.650} & \cellcolor{taskBenchmarkSecond}0.550 & \cellcolor{taskBenchmarkBest}\textbf{0.650} & 0.325 \\
        T08 & Beaker\_Stirrer\_Bar\_Button
            & 0.525 & \cellcolor{taskBenchmarkBest}\textbf{0.575} & \cellcolor{taskBenchmarkSecond}0.550 & 0.275 \\
        T09 & HT-S
            & \cellcolor{taskBenchmarkBest}\textbf{0.475} & 0.175 & \cellcolor{taskBenchmarkSecond}0.250 & 0.050 \\
        T10 & ROR
            & \cellcolor{taskBenchmarkSecond}0.600 & 0.550 & \cellcolor{taskBenchmarkBest}\textbf{0.700} & 0.075 \\
        \midrule
        \multicolumn{2}{l}{Average (long-horizon)} & \cellcolor{taskBenchmarkBest}\textbf{0.563} & 0.463 & \cellcolor{taskBenchmarkSecond}0.538 & 0.181 \\
        \multicolumn{2}{l}{Average} & \cellcolor{taskBenchmarkSecond}0.675 & 0.590 & \cellcolor{taskBenchmarkBest}\textbf{0.678} & 0.440 \\
        \bottomrule
    \end{tabularx}
    \par\smallskip
    \parbox{\linewidth}{\footnotesize
        \textit{Note.} Results are aggregated over 20 trials on Flexiv Rizon~4 and 20 trials on Franka FR3, totaling 40 trials per task and policy.
    }
\end{table*}

\subsection{Experimental Setup}
We benchmark four trained policies on SAGE-LabBench: the vision-language-action (VLA) models $\pi_{0.5}$~\citep{pi05_2025}, GR00T-N1.7~\citep{gr00t_n1_2025}, and InternVLA-A1.5~\citep{internvla_a15_2026}, and the world action model (WAM) LingBot-VA~\citep{lingbotva_2026}.
Each policy is trained jointly across all 10 tasks using the full set of 2,000 demonstration episodes.
We assess closed-loop performance using success rate (SR) and compliance rate (CR), computed according to the task-specific success and step-completion criteria specified in Appendix~\ref{app:real-world-task-details}.

\paragraph{Training Details.}
All tasks use RGB observations from three cameras positioned at the robot wrist, in front of the robot, and directly above the workspace, with a default image resolution of $224 \times 224$ pixels per camera.
Training configurations are primarily based on the open-source implementations of $\pi_{0.5}$, GR00T-N1.7, InternVLA-A1.5, and LingBot-VA, with training performed on eight NVIDIA A800 GPUs.
We maintain a constant learning rate of $1 \times 10^{-4}$ and a fixed action chunk length of 50 throughout training.


\subsection{Case Study}
Tables~\ref{tab:task_benchmark_SR} and~\ref{tab:task_benchmark_CR} reveal a substantial gap between short-horizon liquid handling and reliable execution of composed wet-lab workflows. 
Overall, InternVLA-A1.5 achieves the highest success rate (67.8\%) and compliance rate (85.1\%), followed by $\pi_{0.5}$ (67.5\% and 83.2\%), GR00T-N1.7 (59.0\% and 78.0\%), and LingBot-VA (44.0\% and 69.6\%).


\begin{table*}[t]
    \centering
    \small
    \definecolor{taskBenchmarkBest}{HTML}{A8D18D}
    \definecolor{taskBenchmarkSecond}{HTML}{E2EFDA}
    \definecolor{taskBenchmarkGroup}{HTML}{EDEDED}
    \setlength{\tabcolsep}{1.5pt}
    \setlength{\fboxsep}{0.8pt}
    \renewcommand{\arraystretch}{1.03}
    \caption[Closed-loop compliance rates (0--1) on LabBench.]{Closed-loop compliance rates (0--1) on LabBench. All VLAs are trained jointly across tasks. 
    Tasks are grouped by manipulation category. 
    The \protect\colorbox{taskBenchmarkBest}{\textbf{best}} and \protect\colorbox{taskBenchmarkSecond}{second-best} nonzero rates per row are highlighted.}
    \label{tab:task_benchmark_CR}
    \begin{tabularx}{\linewidth}{>{\raggedright\arraybackslash}p{0.07\linewidth}>{\raggedright\arraybackslash}p{0.36\linewidth}*{4}{>{\centering\arraybackslash}X}}
        \toprule
        \textbf{Task ID} & \textbf{Task name} & $\boldsymbol{\pi}_{0.5}$ & \textbf{GR00T-N1.7} & \textbf{InternVLA-A1.5} & \textbf{LingBot-VA} \\
        \midrule
        \rowcolor{taskBenchmarkGroup}
        \multicolumn{6}{l}{\textit{Basic wet-lab manipulation}} \\
        T01 & Cylinder\_Beaker
            & \cellcolor{taskBenchmarkSecond}0.933 & \cellcolor{taskBenchmarkSecond}0.933 & \cellcolor{taskBenchmarkBest}\textbf{0.983} & 0.842 \\
        T02 & Cylinder\_Flask
            & \cellcolor{taskBenchmarkSecond}0.925 & 0.908 & \cellcolor{taskBenchmarkBest}\textbf{0.942} & 0.792 \\
        T03 & Beaker\_Stirrer
            & 0.933 & \cellcolor{taskBenchmarkSecond}0.950 & 0.917 & \cellcolor{taskBenchmarkBest}\textbf{0.983} \\
        \rowcolor{taskBenchmarkGroup}
        \multicolumn{6}{l}{\textit{Bimanual precise wet-lab manipulation}} \\
        T04 & Stopper\_Flask
            & 0.800 & \cellcolor{taskBenchmarkSecond}0.825 & \cellcolor{taskBenchmarkBest}\textbf{0.892} & 0.717 \\
        T05 & Bar\_Flask\_Stirrer
            & \cellcolor{taskBenchmarkBest}\textbf{0.875} & 0.683 & \cellcolor{taskBenchmarkSecond}0.858 & 0.542 \\
        T06 & Left\_Brown\_Right\_Red
            & 0.683 & 0.592 & \cellcolor{taskBenchmarkBest}\textbf{0.808} & \cellcolor{taskBenchmarkSecond}0.725 \\
        \rowcolor{taskBenchmarkGroup}
        \multicolumn{6}{l}{\textit{Bimanual long-horizon wet-lab manipulation}} \\
        T07 & Cylinder\_Funnel\_Liquid\_Flask
            & \cellcolor{taskBenchmarkBest}\textbf{0.881} & \cellcolor{taskBenchmarkSecond}0.825 & 0.794 & 0.669 \\
        T08 & Beaker\_Stirrer\_Bar\_Button
            & \cellcolor{taskBenchmarkBest}\textbf{0.738} & \cellcolor{taskBenchmarkSecond}0.731 & \cellcolor{taskBenchmarkSecond}0.731 & 0.619 \\
        T09 & HT-S
            & \cellcolor{taskBenchmarkBest}\textbf{0.713} & 0.538 & \cellcolor{taskBenchmarkSecond}0.681 & 0.581 \\
        T10 & ROR
            & \cellcolor{taskBenchmarkSecond}0.838 & 0.819 & \cellcolor{taskBenchmarkBest}\textbf{0.900} & 0.488 \\
        \midrule
        \multicolumn{2}{l}{Average (long-horizon)} & \cellcolor{taskBenchmarkBest}\textbf{0.792} & 0.728 & \cellcolor{taskBenchmarkSecond}0.777 & 0.589 \\
        \multicolumn{2}{l}{Average} & \cellcolor{taskBenchmarkSecond}0.832 & 0.780 & \cellcolor{taskBenchmarkBest}\textbf{0.851} & 0.696 \\
        \bottomrule
    \end{tabularx}
    \par\smallskip
    \parbox{\linewidth}{\footnotesize
        \textit{Note.} Results are aggregated over 20 trials on Flexiv Rizon~4 and 20 trials on Franka FR3, totaling 40 trials per task and policy.
    }
\end{table*}

Short-horizon pouring is comparatively tractable, with the three VLA policies outperforming LingBot-VA on both \texttt{Cylinder\_Beaker} and \texttt{Cylinder\_Flask}. 
However, this competence does not consistently extend to workflows combining liquid transfer with apparatus manipulation. 
For $\pi_{0.5}$, success decreases from 82.5\% on \texttt{Cylinder\_Flask} to 65.0\% on \texttt{Cylinder\_Funnel\_Liquid\_Flask} and 60.0\% on ROR, corresponding to reductions of 17.50 and 22.50 percentage points, respectively. 
These extended tasks additionally involve funnel handling and retrieval, with ROR also requiring flask placement on a magnetic stirrer. 
The decline therefore highlights the difficulty of coordinating dependent operations beyond pouring alone.

The evaluated world action model, LingBot-VA, exhibits more severe degradation: its success falls from 62.5\% on \texttt{Cylinder\_Flask} to 32.5\% on \texttt{Cylinder\_Funnel\_Liquid\_Flask} and 7.5\% on ROR, with an average long-horizon success rate of only 18.1\%. 
For these two extended tasks, compliance remains at 66.9\% and 48.8\%, respectively, indicating substantial partial completion despite low overall success. 
Since compliance measures the fraction of prescribed steps completed, these results suggest difficulty converting procedural progress into complete execution. 
However, aggregate compliance cannot establish whether failures specifically occur during funnel storage or stirrer interaction; this interpretation requires stepwise outcomes.

Cross-task comparisons further reveal heterogeneous model strengths. 
InternVLA-A1.5 leads the average success rate in both basic manipulation and precise bimanual manipulation, while $\pi_{0.5}$ leads in the long-horizon category. 
InternVLA-A1.5 ties with $\pi_{0.5}$ for the highest success on \texttt{Cylinder\_Funnel\_Liquid\_Flask} (65.0\%) and leads on ROR (70.0\%), whereas GR00T-N1.7 leads on \texttt{Beaker\_Stirrer\_Bar\_Button} (57.5\%). 
LingBot-VA performs best on \texttt{Beaker\_Stirrer} (97.5\%), demonstrating that its limitations are task dependent. 
InternVLA-A1.5 also leads precise bimanual compliance, reaching 85.3\% versus 78.6\% for $\pi_{0.5}$. 
HT-S remains challenging across policies, with success ranging from 5.0\% to 47.5\%. 
These differences support jointly assessing intermediate progress and complete task success when comparing policies across laboratory task categories. 
These results motivate policies that sustain interarm coordination and track apparatus states while composing reusable skills into complete laboratory workflows.



\begin{wrapfigure}{r}{0.48\textwidth}
    \centering
    \includegraphics[width=\linewidth]{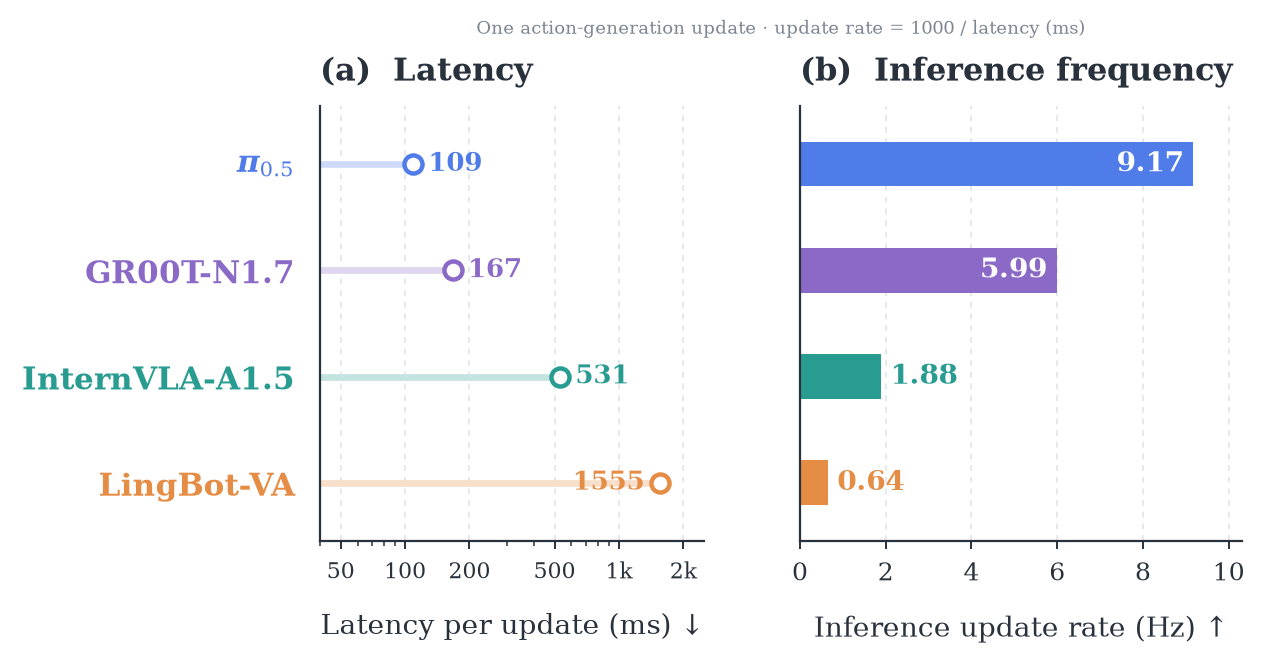}
    \caption{\textbf{Inference efficiency of baselines.}}
    \label{fig:latency}
\end{wrapfigure}

\paragraph{Efficiency.}
Figure~\ref{fig:latency} compares action-generation latency and the corresponding model-side update rates. 
$\pi_{0.5}$ achieves the lowest latency at 109~ms (9.17~Hz), followed by GR00T-N1.7 at 167~ms (5.99~Hz), InternVLA-A1.5 at 531~ms (1.88~Hz), and LingBot-VA at 1555~ms (0.64~Hz). 
Compared with these three baselines, $\pi_{0.5}$ provides speedups of $1.53\times$, $4.87\times$, and $14.27\times$, respectively. 
Lower latency can shorten the delay between an updated observation and its associated action prediction, potentially improving responsiveness during closed-loop laboratory manipulation. 
However, these reciprocal rates characterize model-side inference rather than end-to-end control frequency, which additionally depends on sensing, communication, and actuation overhead.

\begin{table}[t]
    \centering
    \small
    \setlength{\tabcolsep}{2pt}
    \renewcommand{\arraystretch}{1.08}
    \caption{
        Platform-wise success rates (SR, \%).
        Overall and long-horizon results are macro-averages over
        all ten tasks and tasks T07--T10, respectively.
        Each task--policy pair is evaluated over 20 trials per platform,
        giving 200 overall and 80 long-horizon trials per policy
        and platform.
        Bold values indicate the highest observed rate in each column
        and do not imply statistical significance.
    }
    \label{tab:platform_sr_summary}
    \begin{tabular*}{\linewidth}
        {@{\extracolsep{\fill}}lrrrr@{}}
        \toprule
        \multirow{3}{*}[-0.5ex]{\textbf{Model}}
        & \multicolumn{2}{c}{Flexiv Rizon 4}
        & \multicolumn{2}{c}{Franka Research 3} \\
        \cmidrule(lr){2-3}
        \cmidrule(lr){4-5}
        & \multirow{2}{*}{Overall} & Long-
        & \multirow{2}{*}{Overall} & Long- \\
        & & horizon & & horizon \\
        \midrule
        $\pi_{0.5}$
        & 73.0 & 61.3
        & 62.0 & \textbf{51.3} \\
        GR00T-N1.7
        & \textbf{75.5} & 62.5
        & 42.5 & 30.0 \\
        InternVLA-A1.5
        & 71.0 & \textbf{63.8}
        & \textbf{64.5} & 43.8 \\
        LingBot-VA
        & 51.5 & 20.0
        & 36.5 & 16.3 \\
        \bottomrule
    \end{tabular*}
\end{table}

\paragraph{Platform-wise performance.}
Table~\ref{tab:platform_sr_summary} reveals platform-dependent differences in observed model rankings.
GR00T-N1.7 achieves the highest overall SR on Flexiv Rizon~4 (75.5\%), whereas InternVLA-A1.5 achieves the highest overall SR on Franka Research~3 (64.5\%).
For long-horizon tasks, the highest observed SR is obtained by InternVLA-A1.5 on Rizon~4 (63.8\%) and by $\pi_{0.5}$ on Franka Research~3 (51.3\%).
The comparisons are descriptive: attributing the differences to robot embodiment requires controlling for training data, sensing, action adaptation, and deployment settings.

\section{Conclusion and Limitations}
This work presented SAGE-LabBench, a real-robot benchmark for evaluating generalist policies on wet-lab manipulation across ten tasks and two robotic embodiments.
Its hierarchical task organization spans basic single-arm operations, precise bimanual manipulation, and extended workflows involving material transfer, apparatus handling, and instrument interaction.
The accompanying dataset provides 2,000 demonstrations totaling 53.67~h, supporting policy learning from synchronized visual observations and robot states.
RoboBridge connects the benchmark to vision-language-action models and world action models through shared data processing, training, deployment, and observation-action interfaces.
The evaluation protocol combines success rate and procedural compliance rate to characterize complete task execution and intermediate progress under explicit laboratory task criteria.
Experiments with four trained policies reveal that competence in elementary operations does not consistently extend to reliable execution of composed bimanual workflows.
The strongest overall policy, InternVLA-A1.5, achieves 67.8\% success across all tasks, while its average success on long-horizon tasks is only 53.8\%.
Differences between compliance and success further demonstrate the importance of evaluating procedural progress alongside final outcomes.
These findings establish a common experimental basis for studying laboratory manipulation and motivate further development of policies that maintain coordination, track apparatus states, and complete dependent operations.

\paragraph{Limitations.} 
SAGE-LabBench evaluates physical laboratory manipulation within a controlled experimental scope, and several aspects of practical deployment remain unverified.
The current suite covers ten tasks on two embodiments, with variation concentrated on initial object positions and limited coverage of apparatus and material diversity.
The four policies in the main benchmark tables are trained on the benchmark tasks; consequently, these results do not establish generalization to unseen procedures, unfamiliar equipment, or additional robot platforms.
The evaluation also emphasizes observable manipulation outcomes, including placement, containment, and equipment state, without quantifying liquid transfer accuracy, contamination, or reaction yield.
Success rate and compliance rate therefore characterize procedural execution but do not establish the scientific validity of an experiment.
Moreover, aggregate compliance cannot identify the particular operations responsible for failure without additional analysis of individual steps.
The demonstrated capabilities concern execution of prescribed instructions; selecting experimental conditions, adapting procedures from analytical measurements, and determining whether scientific objectives are achieved remain outside the evaluation.
Future work should extend protocol and material diversity, incorporate quantitative experimental measurements, evaluate adaptation and human interaction under less constrained laboratory conditions.

\begin{figure}[htbp]
    \centering\includegraphics[width=0.9\linewidth]{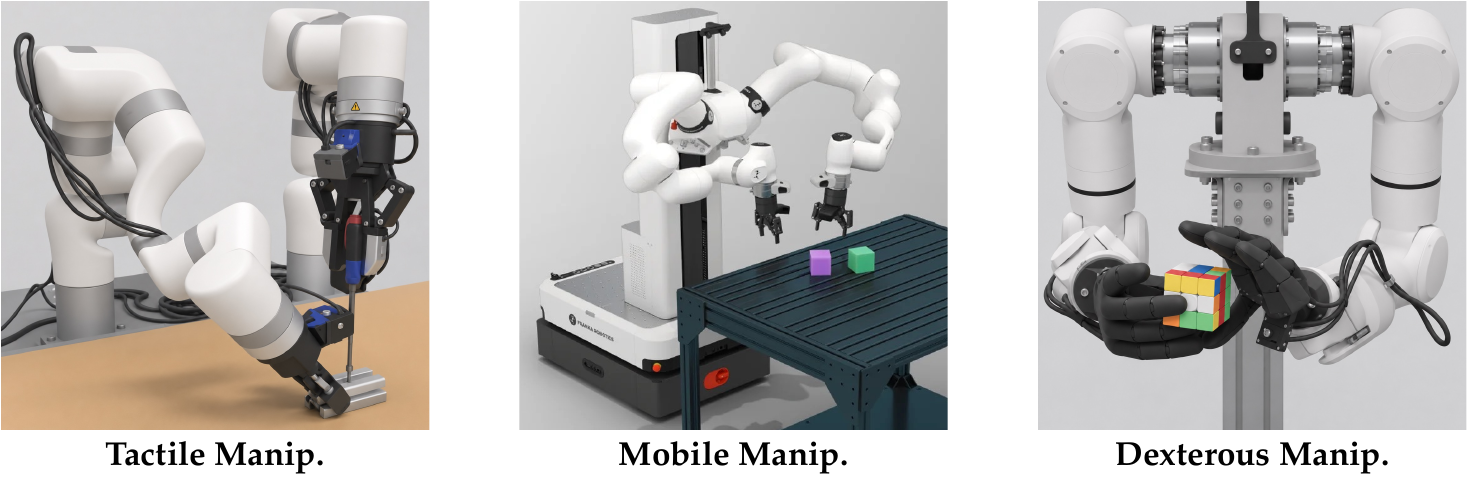}
    \caption{
\textbf{Future extensions of SAGE-LabBench.}
SAGE-LabBench will be continuously expanded to broader manipulation scenarios and embodiments, including dexterous hand manipulation, tactile manipulation, and mobile manipulation.
Planned extensions include tactile-guided manipulation for contact-sensitive laboratory operations, mobile manipulation for transporting samples and coordinating tasks across workstations, and dexterous hand manipulation for operating small tools and handling diverse labware. 
These directions aim to broaden the evaluation of robot capabilities required by multistage scientific protocols.
    }
    \label{fig:Future}
    \vspace{-10pt}
\end{figure}

\paragraph{Future Work.} 
SAGE-LabBench is designed as an extensible platform for evaluating the physical capabilities required by scientific experiments. 
Future releases will expand the task suite to cover laboratory procedures that demand greater dexterity, contact awareness, and mobility, as illustrated in Figure~\ref{fig:Future}. 
Dexterous hand manipulation will target operations such as opening screw-cap vials, actuating pipettes, and reorienting small laboratory tools, enabling evaluation of fine-grained control during sample preparation and reagent handling.
Tactile-guided manipulation will investigate how contact and slip feedback can support force regulation during stopper insertion, tool engagement, and the handling of fragile glassware. 
Mobile manipulation will extend evaluation beyond a single workbench to sample transport and instrument interaction across preparation, reaction, and characterization stations. 
Across these directions, we plan to support multiple robot embodiments while documenting differences in sensing and actuation and standardizing task conditions where applicable. 
Evaluation will increasingly incorporate experimental requirements, including material-transfer accuracy, spill prevention, instrument-state verification, and human intervention, to assess how manipulation capabilities contribute to reliable completion of scientific workflows.

\end{bodylayout}

\appendix
\section{Contributors and Acknowledgments}
\label{sec:contributors}

\subsection{Core Contributors}


\begingroup
\renewcommand{\thefootnote}{\fnsymbol{footnote}}
\footnotetext[1]{Core contributors.\quad \textsuperscript{\textdagger} Corresponding author.}
\endgroup

\noindent\textbf{Task Design and Data Infrastructure}\\*
Hongtao Zhang*

\noindent\textbf{Real-Robot and Teleoperation Infrastructure}\\*
Yili Tang*, 
Yuan Gao*,  
Haotong Luan*

\noindent\textbf{Model Training}\\*
Jiarui Li*, 
Zhangrui Zhao*, 
Chaojian Shi*,
Haoxiang Ma*

\noindent\textbf{Mechanical Design and Software Develop}\\*
Qing Hu*,
Quanli Xuan*, 
Jiankun Ren*,
Xinyi Ye*,
Jin Dai*

\noindent\textbf{Project Leads}\\*
Bin Zhao\textsuperscript{\textdagger},
Weinan Zhang\textsuperscript{\textdagger},
Jiafei Cao\textsuperscript{\textdagger}

\subsection{Contributors}

\noindent
Yunsong Zhou, 
Dongzhan Zhou, 
Dong Wang, 
Zhigang Wang, 
Xing Gao, 
Kailin Li,
Yang Li,
Zhaoyang Lyu, 
Xiaoxu Xu, 
Xinyu Zhan, 
Yuxiang Zhou, 
Liqun He, 
Ziyan He, 
Jiaqi Liu

\newpage

\section{Real-World Wet-lab Benchmark Tasks Details}

\subsection{Details of Primitive Tasks, Compliance Criteria, and Evaluation Protocols}
\label{app:real-world-task-details}

This section provides a detailed description of the $10$ primitive tasks performed by \textit{SAGElab-bench}. 
The performance of each primitive task is evaluated using two metrics: Success Rate (SR) and Compliance Rate (CR), where SR represents the ratio of successful trials to total trials, and CR measures the fraction of prescribed steps completed in each episode.


\begin{figure}[H]
    \centering\includegraphics[width=0.9\linewidth]{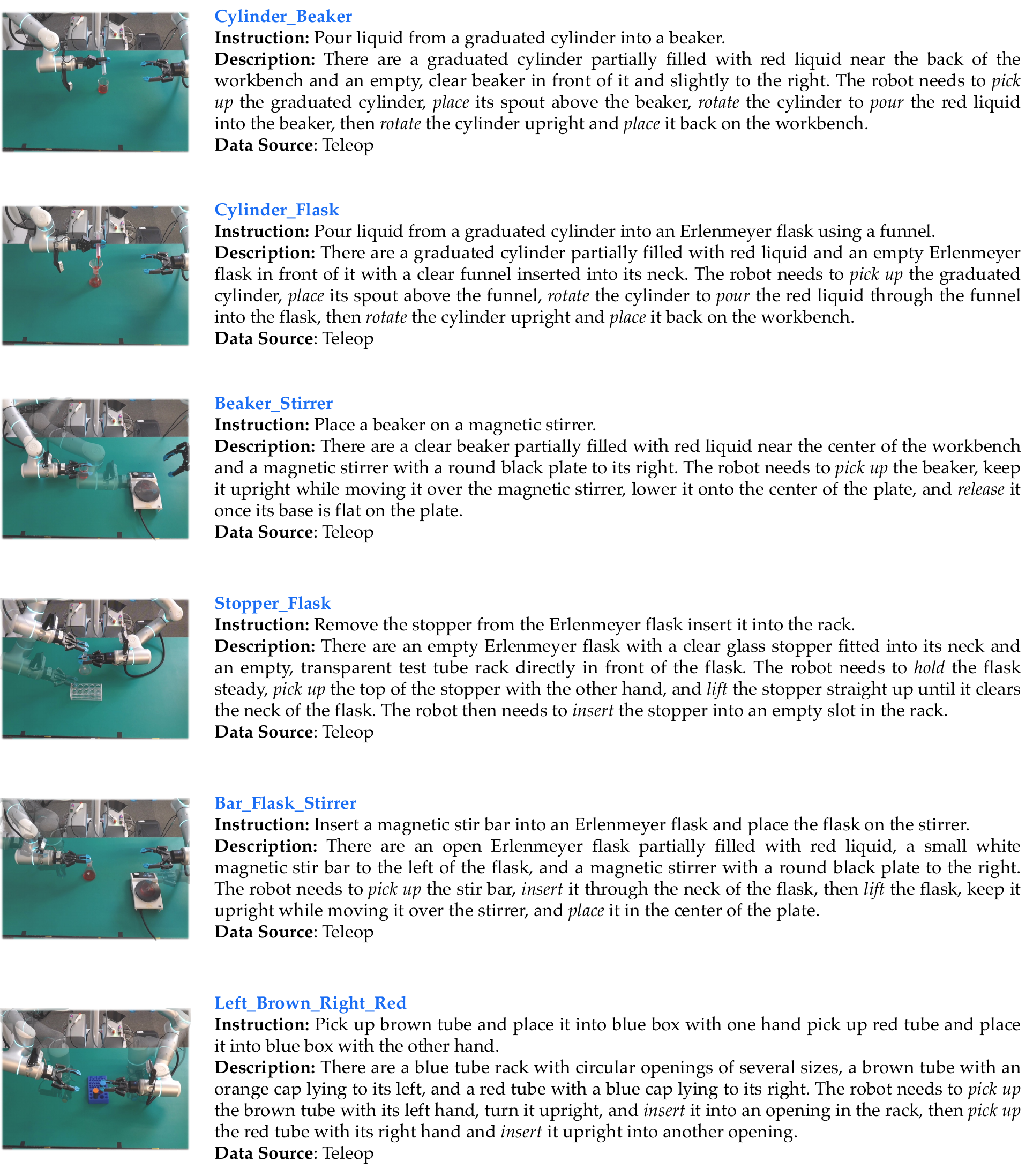}
    \caption{\textbf{The short-horizon task.}}
    \label{fig:basic_task}
\end{figure}

\begin{figure}[H]
    \centering\includegraphics[width=0.9\linewidth]{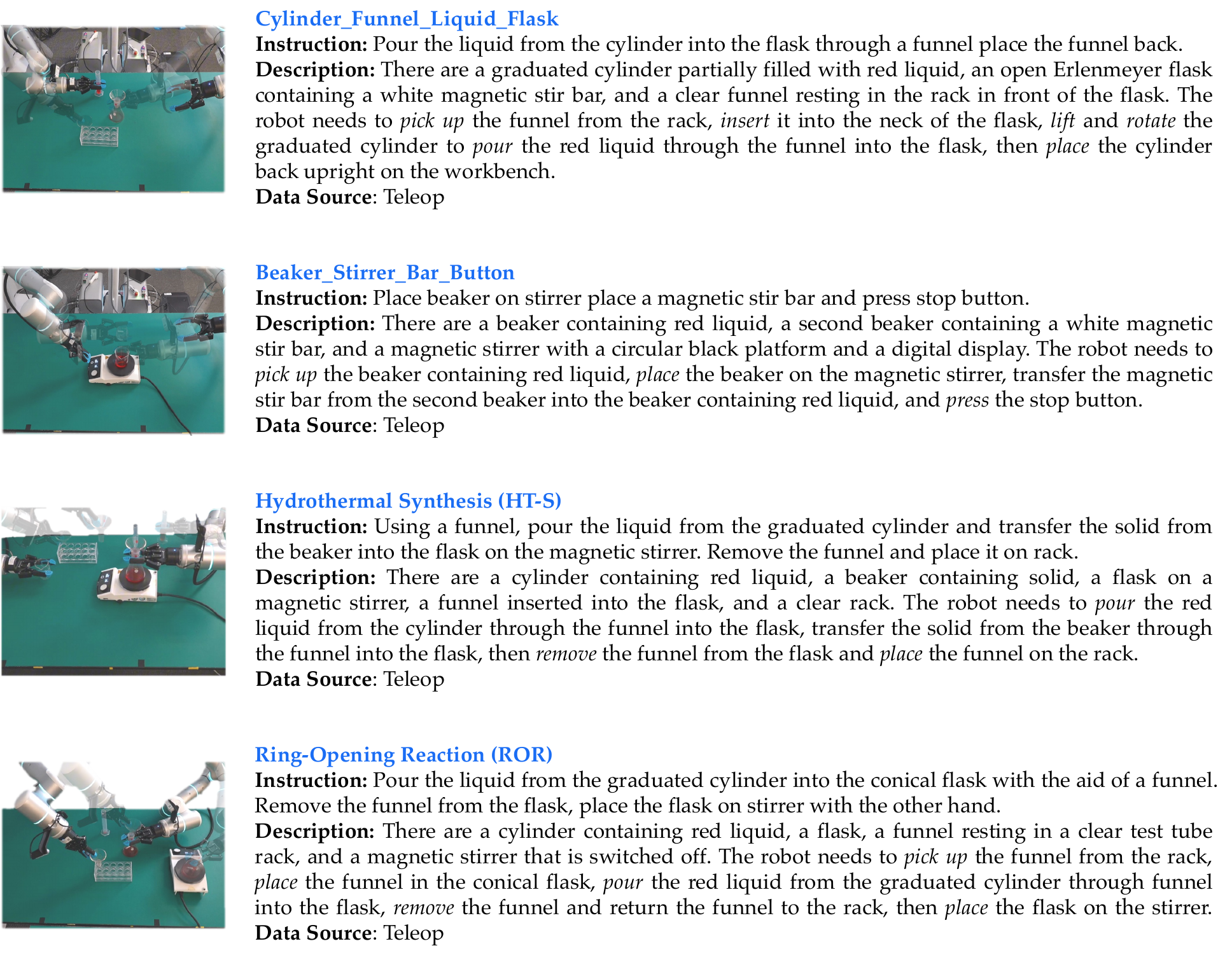}
    \caption{\textbf{The long-horizon task.}}
    \label{fig:long_horizon_task}
\end{figure}

\paragraph{Metrix.}
Based on the success criteria, the Success Rate (SR) is calculated over 20 trials per task--policy pair on each embodiment (40 trials in total) by dividing the number of successful trials by the total number of trials.
Specifically, the Success Rate is given by:
\[
SR = \frac{\text{Number of successful trials}}{\text{Total number of trials}}.
\]
For each episode, the Compliance Rate (CR) is the number of completed steps divided by the total number of prescribed steps for that episode. A step is counted as completed when its corresponding compliance criterion is satisfied.
\[
CR = \frac{\text{Number of completed steps}}{\text{Total number of prescribed steps}}.
\]
For the ROR subtask analysis, the progress rate (PR) is the mean fraction of completed subtasks across all trials, equivalently the average success rate over the 14 fine-grained subtasks.
This subtask-level measure is reported separately from CR, which is evaluated using the task-specific compliance criteria listed below.
\[
PR
= \frac{1}{K}\sum_{i=1}^{K} SR_i,
\]
\noindent\textbf{Notice.} Steps must be completed strictly in their numbered order, with all required preconditions satisfied at the time of execution. A step is counted toward CR only when these requirements and its corresponding compliance criterion are satisfied.
The average CR is the mean of the per-episode rates across $20$ evaluation episodes per embodiment, totaling $40$ episodes across the $2$ embodiments.



\newpage

\begingroup
\begin{enumerate}[
    label=\arabic*.,
    leftmargin=1.5em,
    labelsep=0.5em,
    topsep=0pt,
    itemsep=0pt,
    parsep=0pt
]
    \Needspace{10\baselineskip}
    \item \textbf{Cylinder\_Beaker}

    \vspace{0.75em}
    {\centering
        \includegraphics[width=0.92\linewidth]{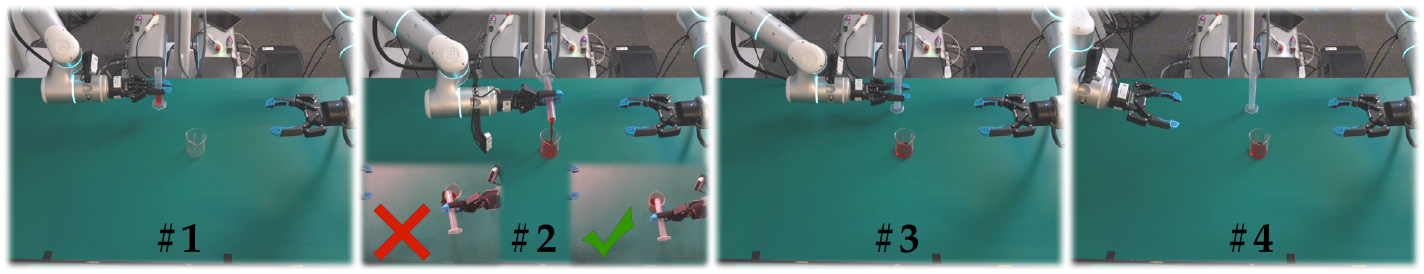}\par
    }
    \vspace{0.5em}

    \begin{itemize}[
        label=\textbullet,
        leftmargin=1.5em,
        labelsep=0.5em,
        topsep=0pt,
        itemsep=2pt,
        parsep=0pt
    ]
        \item \textbf{Success criteria.}
        The liquid is poured into the beaker, the graduated cylinder is returned to an upright position, and there are no visible spills on the work surface.
        The entire experimental procedure must be completed within 300 seconds.

        \item \textbf{Randomization.}
        The initial positions of the graduated cylinder and the beaker are varied across episodes. The initial liquid level is fixed.

        \item \textbf{Compliance criteria.}
        $C_1$ Pick up the graduated cylinder. $C_2$ Pour the liquid into the beaker. $C_3$ Place the graduated cylinder back upright. $C_4$ Return to the initial position.
        Only $C_1$--$C_3$ are included in CR scoring; $C_4$ is excluded.
    \end{itemize}

    \Needspace{10\baselineskip}
    \item \textbf{Cylinder\_Flask}

    \vspace{0.75em}
    {\centering
        \includegraphics[width=0.92\linewidth]{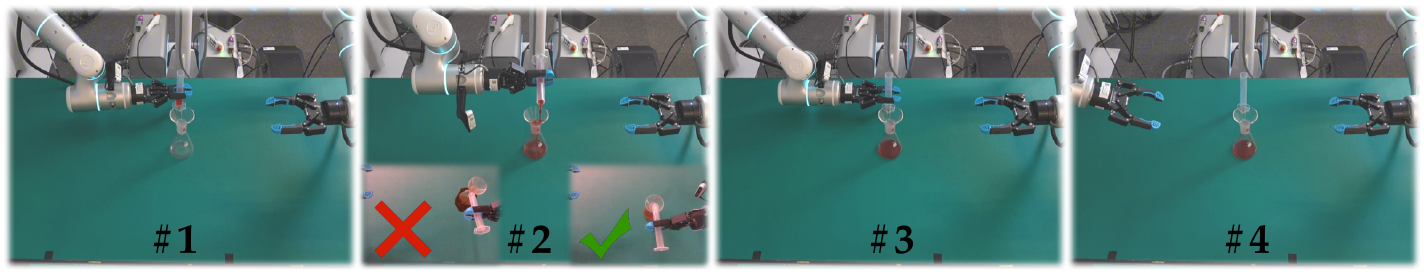}\par
    }
    \vspace{0.5em}

    \begin{itemize}[
        label=\textbullet,
        leftmargin=1.5em,
        labelsep=0.5em,
        topsep=0pt,
        itemsep=2pt,
        parsep=0pt
    ]
        \item \textbf{Success criteria.}
        The liquid is poured through the funnel into the conical flask, the graduated cylinder is returned to an upright position, and there are no visible spills on the work surface.
        The entire experimental procedure must be completed within 300 seconds.

        \item \textbf{Randomization.}
        The initial positions of the graduated cylinder and the conical flask are varied across episodes. The initial liquid level is fixed.

        \item \textbf{Compliance criteria.}
        $C_1$ Pick up the graduated cylinder. $C_2$ Pour the liquid into the flask through the funnel. $C_3$ Place the graduated cylinder back upright. $C_4$ Return to the initial position.
        Only $C_1$--$C_3$ are included in CR scoring; $C_4$ is excluded.
    \end{itemize}

    \Needspace{10\baselineskip}
    \item \textbf{Beaker\_Stirrer}

    \vspace{0.75em}
    {\centering
        \includegraphics[width=0.92\linewidth]{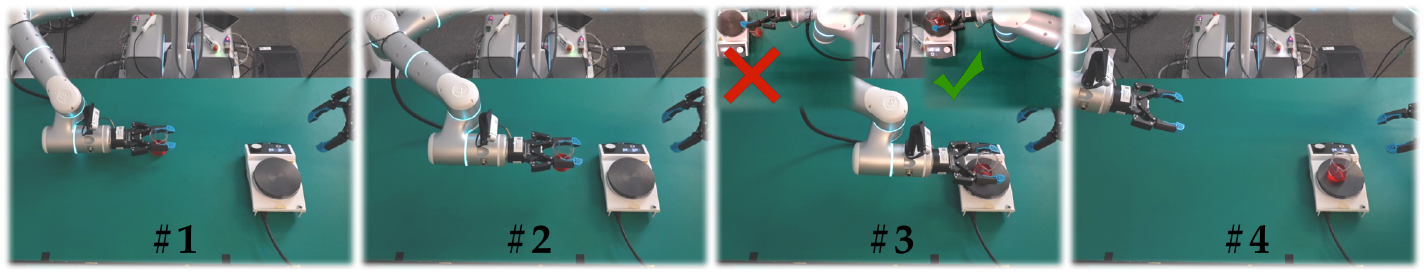}\par
    }
    \vspace{0.5em}

    \begin{itemize}[
        label=\textbullet,
        leftmargin=1.5em,
        labelsep=0.5em,
        topsep=0pt,
        itemsep=2pt,
        parsep=0pt
    ]
        \item \textbf{Success criteria.}
        The beaker is placed stably on the stirrer plate.
        The entire experimental procedure must be completed within 300 seconds.

        \item \textbf{Randomization.}
        The initial position of the beaker is varied across episodes. The initial position of the magnetic stirrer is fixed.

        \item \textbf{Compliance criteria.}
        $C_1$ Pick up the beaker. $C_2$ Lift the beaker steadily. $C_3$ Place the beaker on the stirrer plate. $C_4$ Return to the initial position.
        Only $C_1$--$C_3$ are included in CR scoring; $C_4$ is excluded.
    \end{itemize}

    \Needspace{10\baselineskip}
    \item \textbf{Stopper\_Flask}

    \vspace{0.75em}
    {\centering
        \includegraphics[width=0.92\linewidth]{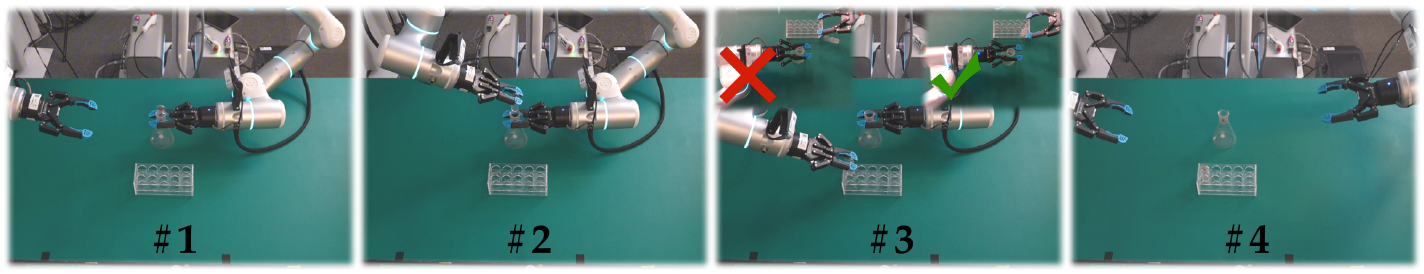}\par
    }
    \vspace{0.5em}

    \begin{itemize}[
        label=\textbullet,
        leftmargin=1.5em,
        labelsep=0.5em,
        topsep=0pt,
        itemsep=2pt,
        parsep=0pt
    ]
        \item \textbf{Success criteria.}
        The stopper is fully removed and placed at the designated location.
        The entire experimental procedure must be completed within 300 seconds.

        \item \textbf{Randomization.}
        The initial position of the conical flask is varied across episodes. The initial position of the rack is fixed.

        \item \textbf{Compliance criteria.}
        $C_1$ Hold the conical flask. $C_2$ Remove the stopper. $C_3$ Place the stopper on the rack. $C_4$ Return to the initial position.
        Only $C_1$--$C_3$ are included in CR scoring; $C_4$ is excluded.
    \end{itemize}

    \Needspace{10\baselineskip}
    \item \textbf{Bar\_Flask\_Stirrer}

    \vspace{0.75em}
    {\centering
        \includegraphics[width=0.92\linewidth]{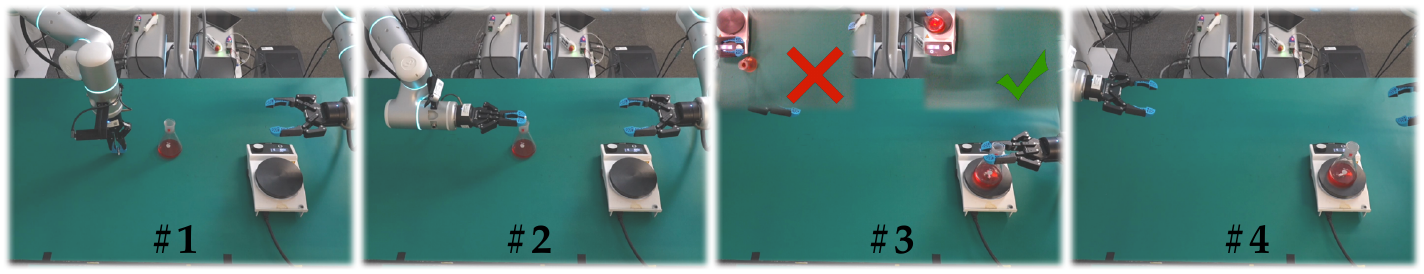}\par
    }
    \vspace{0.5em}

    \begin{itemize}[
        label=\textbullet,
        leftmargin=1.5em,
        labelsep=0.5em,
        topsep=0pt,
        itemsep=2pt,
        parsep=0pt
    ]
        \item \textbf{Success criteria.}
        The stir bar is inside the flask, and the conical flask is on the stirrer.
        The entire experimental procedure must be completed within 300 seconds.

        \item \textbf{Randomization.}
        The initial position of the conical flask is varied across episodes. The initial positions of the stir bar and the magnetic stirrer are fixed.

        \item \textbf{Compliance criteria.}
        $C_1$ Pick up the stir bar. $C_2$ Put the stir bar into the conical flask. $C_3$ Place the conical flask on the stirrer plate. $C_4$ Return to the initial position.
        Only $C_1$--$C_3$ are included in CR scoring; $C_4$ is excluded.
    \end{itemize}

    \Needspace{10\baselineskip}
    \item \textbf{Left\_Brown\_Right\_Red}

    \vspace{0.75em}
    {\centering
        \includegraphics[width=0.92\linewidth]{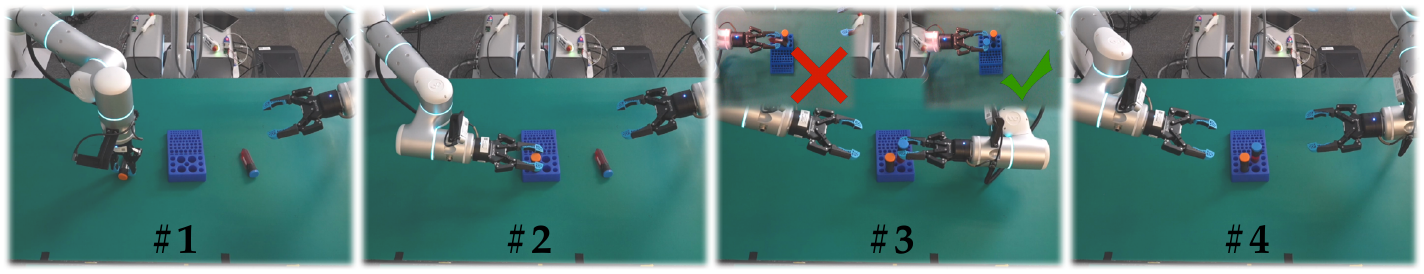}\par
    }
    \vspace{0.5em}

    \begin{itemize}[
        label=\textbullet,
        leftmargin=1.5em,
        labelsep=0.5em,
        topsep=0pt,
        itemsep=2pt,
        parsep=0pt
    ]
        \item \textbf{Success criteria.}
        Both centrifuge tubes are inserted into the blue box.
        The entire experimental procedure must be completed within 300 seconds.

        \item \textbf{Randomization.}
        The initial brown tube position and the initial red tube position are varied across episodes. The position of the blue box is fixed.

        \item \textbf{Compliance criteria.}
        $C_1$ Pick up the centrifuge tube. $C_2$ Insert the brown tube into the blue box. $C_3$ Insert the red tube into the blue box. $C_4$ Return to the initial position.
        Only $C_1$--$C_3$ are included in CR scoring; $C_4$ is excluded.
    \end{itemize}

    \Needspace{10\baselineskip}
    \item \textbf{Cylinder\_Funnel\_Liquid\_Flask}

    \vspace{0.75em}
    {\centering
        \includegraphics[width=0.92\linewidth]{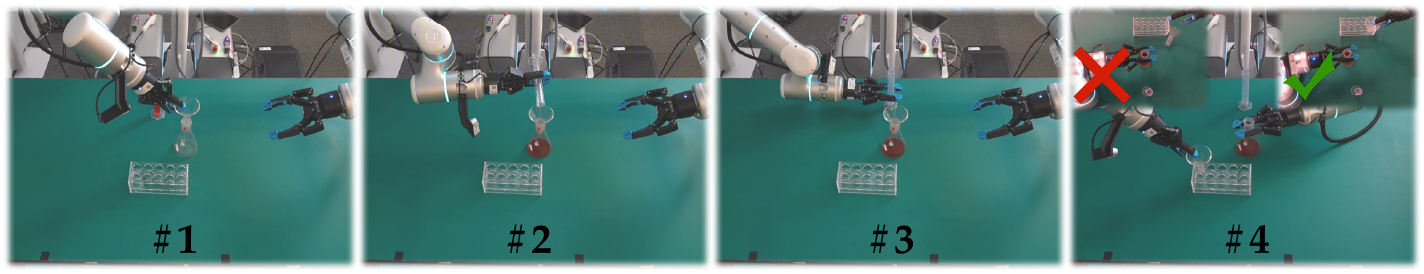}\par
    }
    \vspace{0.5em}

    \begin{itemize}[
        label=\textbullet,
        leftmargin=1.5em,
        labelsep=0.5em,
        topsep=0pt,
        itemsep=2pt,
        parsep=0pt
    ]
        \item \textbf{Success criteria.}
        The liquid must be transferred into the target conical flask. 
        No spills occur throughout pouring, the graduated cylinder is returned to an upright position, and the funnel is returned to the rack without falling off.
        The entire experimental procedure must be completed within 600 seconds.

        \item \textbf{Randomization.}
        The initial positions of the graduated cylinder, the conical flask, and the rack are varied across episodes.

        \item \textbf{Compliance criteria.}
        $C_1$ Insert the funnel into the flask neck. $C_2$ Pour the liquid into the conical flask through the funnel. $C_3$ Place the graduated cylinder back upright. $C_4$ Remove the funnel and release it onto the rack.
    \end{itemize}

    \Needspace{10\baselineskip}
    \item \textbf{Beaker\_Stirrer\_Bar\_Button}

    \vspace{0.75em}
    {\centering
        \includegraphics[width=0.92\linewidth]{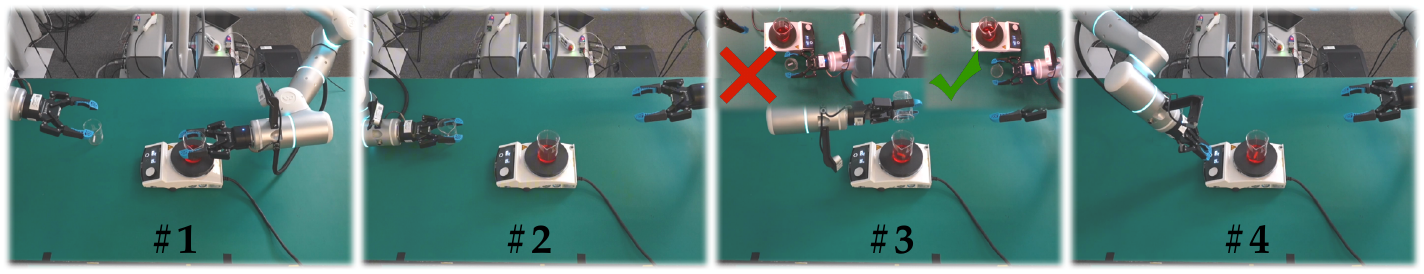}\par
    }
    \vspace{0.5em}

    \begin{itemize}[
        label=\textbullet,
        leftmargin=1.5em,
        labelsep=0.5em,
        topsep=0pt,
        itemsep=2pt,
        parsep=0pt
    ]
        \item \textbf{Success criteria.}
        The stir bar is inside the beaker, and the stirrer indicates that it has stopped.
        The entire experimental procedure must be completed within 600 seconds.

        \item \textbf{Randomization.}
        The initial position of the beaker is varied across episodes. The initial position of the magnetic stirrer is fixed.

        \item \textbf{Compliance criteria.}
        $C_1$ Place the beaker on the stirrer. $C_2$ Pick up the beaker containing the stir bar. $C_3$ Transfer the stir bar into the beaker. $C_4$ Press the stop button.
    \end{itemize}

    \Needspace{10\baselineskip}
    \item \textbf{Hydrothermal Synthesis (HT-S)}

    \vspace{0.75em}
    {\centering
        \includegraphics[width=0.92\linewidth]{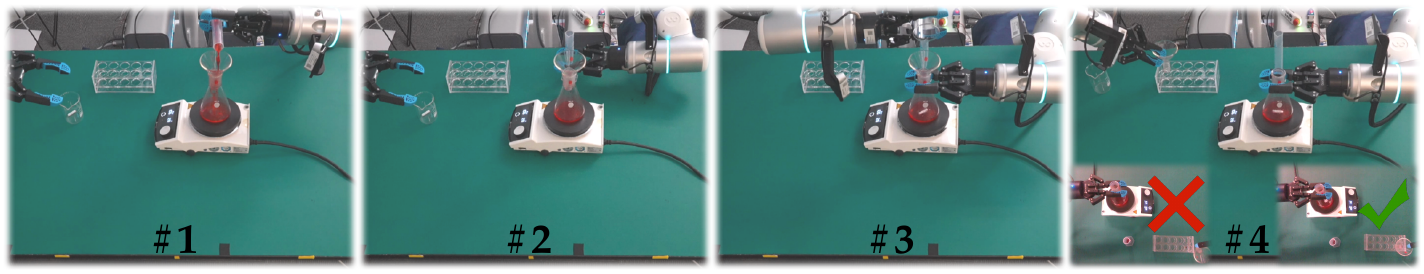}\par
    }
    \vspace{0.5em}

    \begin{itemize}[
        label=\textbullet,
        leftmargin=1.5em,
        labelsep=0.5em,
        topsep=0pt,
        itemsep=2pt,
        parsep=0pt
    ]
        \item \textbf{Success criteria.}
        No spills occur throughout pouring, the solid is transferred from the beaker into the flask, and the funnel is returned to the rack without falling off.
        The entire experimental procedure must be completed within 600 seconds.

        \item \textbf{Randomization.}
        The initial positions of the graduated cylinder and the conical flask are varied across episodes. The initial positions of the magnetic stirrer and the rack are fixed.

        \item \textbf{Compliance criteria.}
        $C_1$ Pour the liquid from the graduated cylinder into the flask through the funnel. $C_2$ Place the graduated cylinder back upright. $C_3$ Transfer the solid from the beaker into the flask. $C_4$ Remove the funnel and insert it into the rack.
    \end{itemize}

    \Needspace{10\baselineskip}
    \item \textbf{Ring-Opening Reaction (ROR)}

    \vspace{0.75em}
    {\centering
        \includegraphics[width=0.92\linewidth]{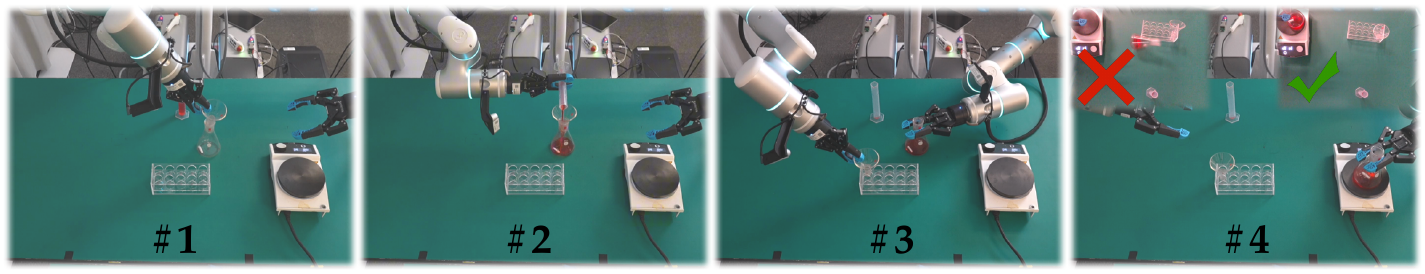}\par
    }
    \vspace{0.5em}

    \begin{itemize}[
        label=\textbullet,
        leftmargin=1.5em,
        labelsep=0.5em,
        topsep=0pt,
        itemsep=2pt,
        parsep=0pt
    ]
        \item \textbf{Success criteria.}
        No spills occur throughout pouring, the graduated cylinder is returned to an upright position, the funnel is returned to the rack without falling off, and the conical flask is placed stably on the stirrer plate.
        The entire experimental procedure must be completed within 600 seconds.

        \item \textbf{Randomization.}
        The initial positions of the graduated cylinder, the conical flask, and the rack are varied across episodes. The initial position of the magnetic stirrer is fixed.

        \item \textbf{Compliance criteria.}
        $C_1$ Insert the funnel into the conical flask. $C_2$ Pour the liquid from the graduated cylinder through the funnel. $C_3$ Remove the funnel and insert it into the rack. $C_4$ Place the conical flask on the stirrer.
    \end{itemize}
\end{enumerate}
\endgroup




\section{Long-horizon Experiment Subtask Results}
\label{app:Long-horizon-subtask-results}

\begin{figure}[H]
    \centering\includegraphics[width=\linewidth]{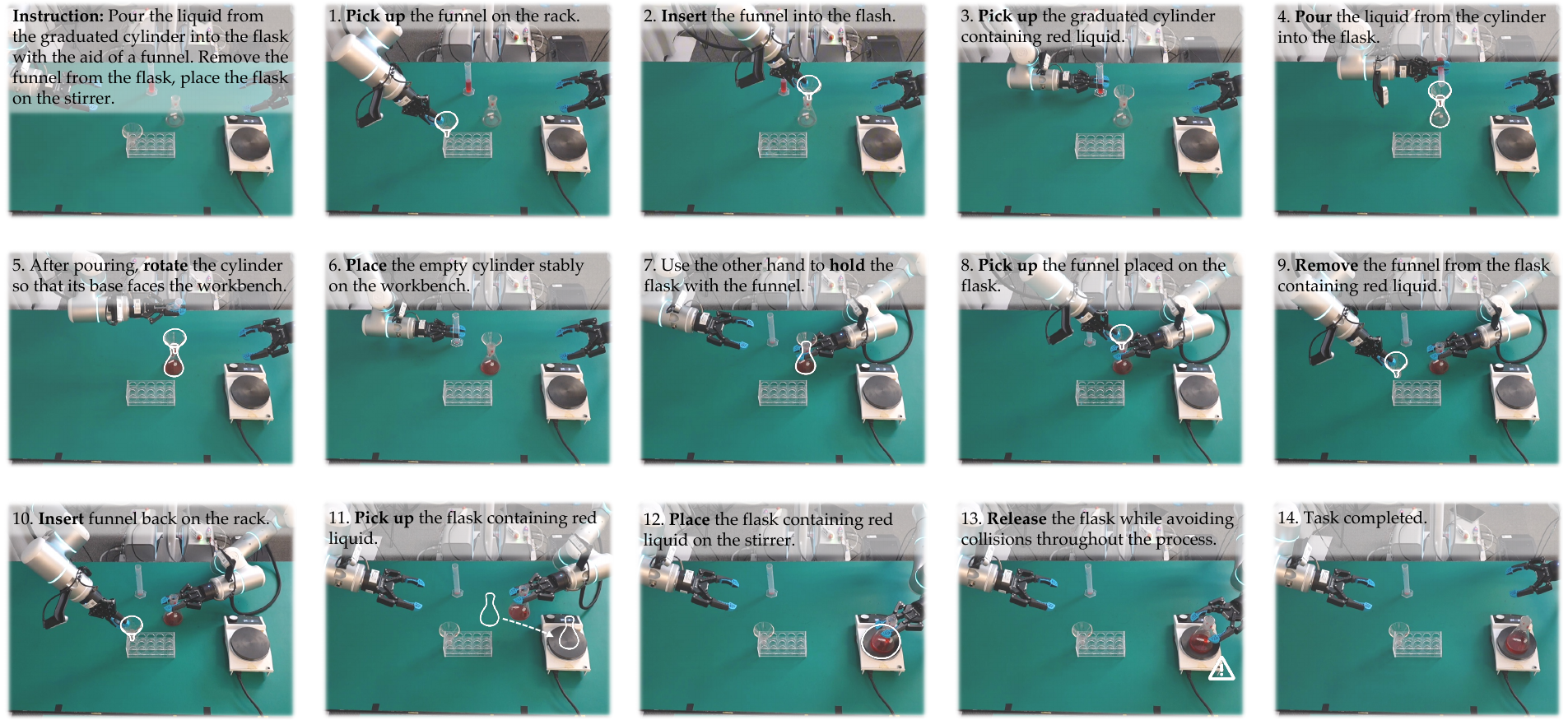}
    \caption{\textbf{The long-horizon ROR task.} 
    The first panel gives the full instruction, followed by the execution sequence from picking up the funnel and pouring the liquid to returning the funnel to its rack and placing the flask onto the stirrer. The last panel shows the completed state. White outlines mark the object or target involved in each step.}
    \label{fig:mof_subtask}
    \vspace{-15pt}
\end{figure}

\begin{table}[H]
    \centering
    \caption{\textbf{Subtask success rates and overall task progress rates on ROR Experiments.}}
    \vspace{-10pt}
    \label{tab:mof_subtasks}
    \vspace{3pt}\begin{tabular}{clcccc}
        \toprule
        \# & Subtask & $\pi_{0.5}$ & GR00T-N1.7 & InterVLA-A1.5 & Lingbot-VA \\
        \midrule
        1  & Pick up funnel from rack           & 100.0 & 100.0 & 100.0 & 97.5 \\
        2  & Insert funnel into flask           & 100.0 & 100.0 & 100.0 & 87.5 \\
        3  & Pick up graduated cylinder         & 100.0 & 100.0 & 100.0 & 82.5 \\
        4  & Pour liquid into flask via funnel  & 100.0 & 97.5 & 100.0 & 80.0 \\
        5  & rotate graduated cylinder          & 100.0 & 97.5 & 100.0 & 80.0 \\
        6  & Place graduated cylinder back      & 97.5 & 90.0 & 100.0 & 77.5 \\
        7  & Hold flask with funnel steady      & 97.5 & 90.0 & 100.0 & 50.0 \\
        8  & Pick up funnel from flask          & 97.5 & 90.0 & 100.0 & 45.0 \\
        9  & Remove funnel from flask           & 97.5 & 90.0 & 92.5 & 45.0 \\
        10 & Place funnel into rack hole        & 75.0 & 75.0 & 70.0 & 12.5 \\
        11 & Pick up flask from workbench       & 62.5 & 75.0 & 70.0 & 7.5 \\
        12 & Place flask onto stirrer           & 60.0 & 55.0 & 70.0 & 7.5 \\
        13 & Release flask steady               & 60.0 & 55.0 & 70.0 & 7.5 \\
        14 & Return to initial position         & 60.0 & 55.0 & 70.0 & 7.5 \\
        \midrule
        \multicolumn{2}{l}{\textbf{Progress rate}} & 86.3 & 83.6 & \textbf{88.8} & 49.1 \\
        \bottomrule
    \end{tabular}
    \par\smallskip
    \parbox{\linewidth}{\footnotesize
        \textbf{Notice.} Table~\ref{tab:mof_subtasks} reports cumulative success rates along the fine-grained subtask sequence, rather than a direct decomposition of the four-stage compliance rate (CR) reported in Table~\ref{tab:task_benchmark_CR}.
    }
\end{table}

Table~\ref{tab:mof_subtasks} shows that InternVLA-A1.5 achieves the highest progress rate across the 14 ROR subtasks (88.8\%), followed by $\pi_{0.5}$ (86.3\%), GR00T-N1.7 (83.6\%), and LingBot-VA (49.1\%).
For $\pi_{0.5}$ and InternVLA-A1.5, the largest decline occurs when returning the funnel to its rack (subtask~10 in Figure~\ref{fig:mof_subtask}), with success rates falling by 22.5 percentage points relative to the preceding subtask.
GR00T-N1.7 exhibits its largest drop when placing the flask onto the stirrer (subtask~12), from 75.0\% to 55.0\%.
LingBot-VA deteriorates sharply at flask stabilization (subtask~7) and funnel placement (subtask~10), dropping by 27.5 and 32.5 percentage points, respectively.
These results indicate that InternVLA-A1.5 combines reliable early-stage execution with strong final-stage performance, achieving the highest progress rate and final-subtask success rate among evaluated methods on the long-horizon ROR task.

\section{Demonstration Dataset Statistics}
\label{app:dataset-statistics}

The dataset contains 2,000 real-robot demonstrations, with 100 episodes per task on each embodiment. 
At 30\,fps, the 5,796,766 recorded frames correspond to 53.67\,h: 23.35\,h on Flexiv Rizon~4 and 30.32\,h on Franka Research~3.
Table~\ref{tab:dataset-full} provides detailed statistics; task instructions and evaluation criteria appear in Appendix~\ref{app:real-world-task-details}.

\paragraph{Statistical definitions.}
For $N$ episodes comprising $F$ frames, mean frames per episode, mean duration in seconds, and total hours are $F/N$, $F/(30N)$, and $F/(30\times3600)$, respectively. 
Aggregates use summed counts before rounding. 
The recording rate does not specify the robot control frequency.

\begin{table}[H]
    \centering
    \caption{Complete task-by-embodiment demonstration statistics. All entries
    use a recording rate of 30\,fps. Subtotal and overall means are weighted
    by episode count. Durations are computed from unrounded frame counts
    before rounding to two decimal places.}
    \label{tab:dataset-full}
    \small
    \setlength{\tabcolsep}{3pt}
    \renewcommand{\arraystretch}{1.06}
    \begin{tabular*}{\linewidth}{@{\extracolsep{\fill}}llrrrrr@{}}
        \toprule
        Task ID & Task name & Episodes & Mean frames
        & \shortstack{Mean duration\\(s)} & Total frames
        & \shortstack{Duration\\(h)} \\
        \midrule
        \multicolumn{7}{@{}l}{\textbf{Flexiv Rizon 4}} \\
        T01 & \texttt{Cylinder\_Beaker} & 100 & 1,455.66 & 48.52 & 145,566 & 1.35 \\
        T02 & \texttt{Cylinder\_Flask} & 100 & 1,584.79 & 52.83 & 158,479 & 1.47 \\
        T03 & \texttt{Beaker\_Stirrer} & 100 & 1,388.34 & 46.28 & 138,834 & 1.29 \\
        T04 & \texttt{Stopper\_Flask} & 100 & 1,669.38 & 55.65 & 166,938 & 1.55 \\
        T05 & \texttt{Bar\_Flask\_Stirrer} & 100 & 2,164.73 & 72.16 & 216,473 & 2.00 \\
        T06 & \texttt{Left\_Brown\_Right\_Red} & 100 & 1,908.85 & 63.63 & 190,885 & 1.77 \\
        T07 & \texttt{Cylinder\_Funnel\_Liquid\_Flask} & 100 & 3,912.17 & 130.41 & 391,217 & 3.62 \\
        T08 & \texttt{Beaker\_Stirrer\_Bar\_Button} & 100 & 2,479.83 & 82.66 & 247,983 & 2.30 \\
        T09 & \texttt{HT-S} & 100 & 4,137.62 & 137.92 & 413,762 & 3.83 \\
        T10 & \texttt{ROR} & 100 & 4,516.75 & 150.56 & 451,675 & 4.18 \\
        \cmidrule(lr){1-7}
        \multicolumn{2}{@{}l}{Subtotal} & 1,000 & 2,521.81 & 84.06 & 2,521,812 & 23.35 \\
        \midrule
        \multicolumn{7}{@{}l}{\textbf{Franka Research 3}} \\
        T01 & \texttt{Cylinder\_Beaker} & 100 & 2,065.80 & 68.86 & 206,580 & 1.91 \\
        T02 & \texttt{Cylinder\_Flask} & 100 & 2,154.97 & 71.83 & 215,497 & 2.00 \\
        T03 & \texttt{Beaker\_Stirrer} & 100 & 1,373.35 & 45.78 & 137,335 & 1.27 \\
        T04 & \texttt{Stopper\_Flask} & 100 & 2,168.76 & 72.29 & 216,876 & 2.01 \\
        T05 & \texttt{Bar\_Flask\_Stirrer} & 100 & 2,520.85 & 84.03 & 252,085 & 2.33 \\
        T06 & \texttt{Left\_Brown\_Right\_Red} & 100 & 2,715.80 & 90.53 & 271,580 & 2.51 \\
        T07 & \texttt{Cylinder\_Funnel\_Liquid\_Flask} & 100 & 5,294.22 & 176.47 & 529,422 & 4.90 \\
        T08 & \texttt{Beaker\_Stirrer\_Bar\_Button} & 100 & 3,324.18 & 110.81 & 332,418 & 3.08 \\
        T09 & \texttt{HT-S} & 100 & 5,712.01 & 190.40 & 571,201 & 5.29 \\
        T10 & \texttt{ROR} & 100 & 5,419.60 & 180.65 & 541,960 & 5.02 \\
        \cmidrule(lr){1-7}
        \multicolumn{2}{@{}l}{Subtotal} & 1,000 & 3,274.95 & 109.17 & 3,274,954 & 30.32 \\
        \midrule
        \multicolumn{2}{@{}l}{\textbf{Overall}} & \textbf{2,000}
        & \textbf{2,898.38} & \textbf{96.61} & \textbf{5,796,766} & \textbf{53.67} \\
        \bottomrule
    \end{tabular*}
\end{table}

\paragraph{Task-category coverage.}
T01--T03 are basic manipulation tasks, T04--T06 are precise bimanual tasks, and T07--T10 are long-horizon bimanual tasks.
Table~\ref{tab:category-stats} summarizes their episode counts and durations.

\begin{table}[H]
    \centering
    \caption{Data coverage by task category. Durations are computed from
    unrounded frame counts before rounding to two decimal places.}
    \label{tab:category-stats}
    \small
    \setlength{\tabcolsep}{4pt}
    \renewcommand{\arraystretch}{1.12}
    \begin{tabular*}{\linewidth}{@{\extracolsep{\fill}}llrrrr@{}}
        \toprule
        Category & Tasks & Episodes & Flexiv (h) & Franka (h) & Total (h) \\
        \midrule
        Basic single-arm & T01--T03 & 600 & 4.10 & 5.18 & 9.28 \\
        Precise bimanual & T04--T06 & 600 & 5.32 & 6.86 & 12.17 \\
        Long-horizon bimanual & T07--T10 & 800 & 13.93 & 18.29 & 32.22 \\
        \midrule
        All tasks & T01--T10 & 2,000 & 23.35 & 30.32 & 53.67 \\
        \bottomrule
    \end{tabular*}
\end{table}

\newpage
\bibliography{references_40.bib}

\end{document}